%% file: main.tex
\documentclass[11pt]{article}
\input{header_file}

\newcommand{\method}{GBF}

\newcommand{\framework}{Evidential Graph Reasoning}
\newcommand{\frameworklong}{Evidential Graph Reasoning}

\title{Evidential Graph Reasoning for LLM Factuality: A Belief-Function Fusion of Retrieved Triples} %method paper instead of pipeline paper

\author{%
  Afshin Sadeghi\textsuperscript{1}\thanks{Code and interactive paper page: \url{https://www.afshn.com/research/evidential-graph-reasoning/}}\quad
  Sebastian Schmidt\textsuperscript{1} \quad
  Sujan Sai Gannamaneni\textsuperscript{1} \quad
  Michael Mock\textsuperscript{1,2} \\
  \textsuperscript{1}AI Assurance and Assessments (AAA), Fraunhofer IAIS, Germany \\
  \textsuperscript{2}University of Bonn, Germany \\
  \texttt{\{firstname.lastname\}@iais.fraunhofer.de}
}

\begin{document}
\maketitle

\begin{abstract}

\input{abstract_v2}

\end{abstract}

\section{Introduction}
% Section 1: Introduction
% Motivation: LLMs hallucinate.
%Factfulness & explainability are urgent needs.
%Structured data (graphs) are naturally aligned with both.
% What is the central challenge or ambiguity in the field?
% Why do current methods/tools fail to address it coherently?
% What do you propose: a pipeline for paradigm shift
% Preview the components or stages of the framework.

% Motivation: LLMs hallucinate. Previous methods do not focus on explainability.
Large language models (LLMs) are increasingly capable text generators, yet they still produce fluent but factually incorrect outputs. Recent work suggests that hallucination may be intrinsic to current language models rather than a transient limitation \citep{hallucLLMs, kalai2025language}, raising concerns about trustworthiness and factual consistency of LLM-based systems. %and motivating retrieval-augmented systems grounded in external evidence.
%continue to advance in areas such as code generation, reasoning, and multimodal prediction, 
%Large language models (LLMs) demonstrate remarkable capabilities in text generation and are increasingly capable but still generate fluent yet potentially inaccurate information. Furthermore, recent work suggests that hallucination may be intrinsic to current language models rather than a transient limitation \citep{hallucLLMs, kalai2025language}. These challenge raises concerns about the trustworthiness and factual consistency of LLM-based systems and motivates retrieval-augmented systems that ground predictions in external evidence. %Although state-of-the-art models, such as GPT-5, demonstrate remarkable capabilities in text generation, they are prone to hallucinations, in which they confidently generate factually incorrect statements, as observed with older models.    I replaced it with:
%State-of-the-art large language models . However, like earlier models, they remain prone to hallucinations, confidently generating factually incorrect statements.
\begin{figure}[htb] % stays in one column
    \centering
    \includegraphics[width=\linewidth, trim=1 140 1 50, %trim=30 65 30 30 35, 
        clip]{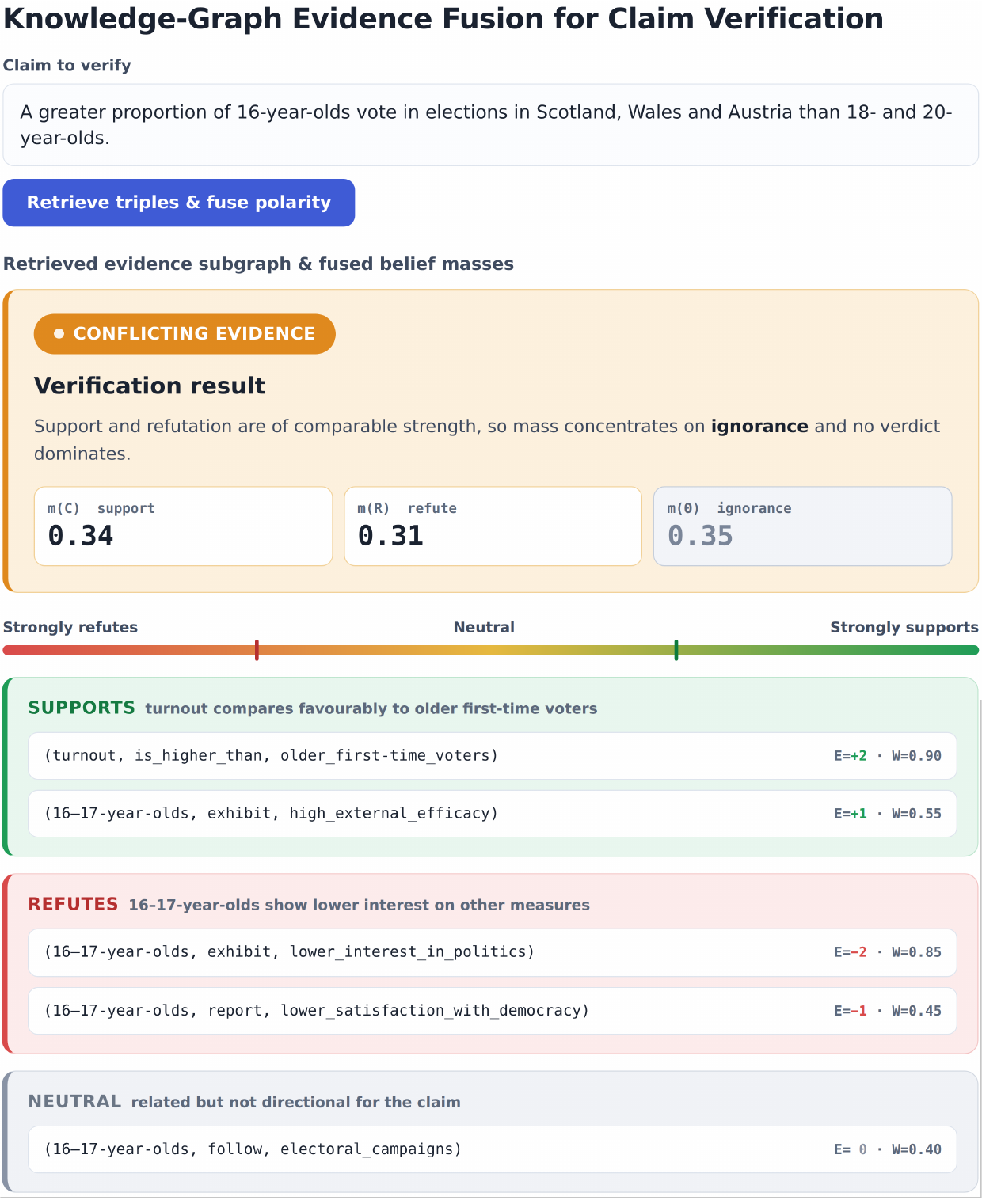} % scale to column width  last one was Plausibility_Scorer2
    \caption{\small Triples with attributed polarity scores. Conflicting retrieved triples can prevent a symbolic verdict: balanced support and refutation are absorbed as ignorance, leading the symbolic layer to abstain.} %Illustrating triples with their attributed polarity scores. Each triple contributes a basic belief assignment. Because the supporting and refuting poles carry nearly equal mass, no verdict dominates, and the fused mass concentrates on ignorance, yielding a Conflicting Evidence outcome.} %An outcome that the system exposes, rather than a single answer forced from contradictory evidence. 
    \label{fig:kg_rag_analysis}
\end{figure} % crop  trim= left  bottom  right  top

\begin{figure*}[t]
\centering
\includegraphics[width=\textwidth]{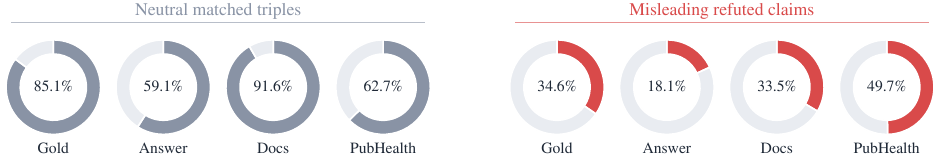}
\caption{\small Noise level on the four benchmarks. \emph{Left:}
share of matched triples that neither support nor refute the claim.
\emph{Right:} share of refuted claims whose retrieved triples support
the claim more often than they refute it. Most retrieved evidence is
non-directional, and up to half of the refuted claims come with
evidence that points the wrong way.}
\label{fig:evidence_pies}
\end{figure*}

% motivation:
\textbf{Factfulness} often refers to consistency with supplied background information rather than universal truth~\cite{factfulnessTradeoff}. In fact verification, a claim is checked against evidence to produce a verdict: confirmed, refuted, or not enough information (NEI). We use \emph{abstention} or \emph{deferral} for the case where a reasoner lacks sufficient
evidence to commit, so the final prediction falls back to the
parametric LLM. Figure \ref{fig:kg_rag_analysis} illustrates conflicting evidence, where retrieved triples point in opposite directions.%, forcing a single verdict is often inappropriate.%, and the reasoner instead surfaces the conflict explicitly, rather than resolving it silently inside an opaque model step.

Retrieval-augmented generation (RAG)~\cite{RAG} addresses these factuality
challenges by grounding predictions in retrieved documents, but document retrieval is sensitive to segmentation and can bury decisive facts in irrelevant context~\cite{liu-etal-2024-lost}. Graph-RAG instead retrieves facts and relations structured as a subgraph, reducing dependence on text chunks and exposing semantic links~\cite{GraphRAG}. However, graph construction can retain source noise and extraction errors, and most Graph-RAG systems still pass retrieved subgraphs back to an LLM for reasoning, leaving evidence combination opaque. 

We benchmark on substantially noisy real-world, uncurated data built
from the raw source documents of AVeriTeC~\citep{schlichtkrull2023averitec}
and from PubHealth \citep{pubhealth}. Across all four benchmarks,
$59$--$92\%$ of matched triples carry no polarity, and for $18$--$50\%$
of refuted claims, most retrieved triples support the claim rather
than refute it (Figure~\ref{fig:evidence_pies}). An LLM reading this evidence
has no explicit signal to separate decisive facts from neutral or
misleading ones, and when it errs, its free-text reasoning does not
expose which piece of evidence caused the error. The problem is
compounded by the tendency of LLMs to overcommit under uncertainty
rather than abstain when evidence is insufficient
\citep{wen2025know, zhou2024relying}. Reliable fact verification over
such evidence therefore needs an explicit abstention mechanism that
can be traced back to the individual facts.

To address these challenges, we propose \frameworklong{} for
knowledge-graph-based claim verification. Rather than treating all
retrieved evidence as equally decisive, we construct a
Dempster--Shafer valuation network over graph-derived triples. It
organizes atomic evidence into a graph belief function
(\method), combining triples through compositional operators for
conjunctive support, causal chains, temporal ordering, and
evidential absence. The symbolic layer commits to a verdict when the fused evidence is
decisive and otherwise defers to the no-retrieval language model.

Our contributions are threefold. First, we introduce an evidential
graph-fusion method for fact verification, with triple-level mass
assignment, compositional graph operators, and a verdict/abstention
rule. Second, we evaluate \framework{} on AVeriTeC and PubHealth with
three language models, showing when symbolic fusion improves over a
strong no-retrieval baseline. Third, we identify a retrieval-binding
boundary: symbolic fusion improves when retrieved evidence carries
directional signal, but this advantage disappears when retrieved
evidence is frequently wrong-signed. Neutral-triple rate and polar coverage provide label-free screening for whether retrieved evidence is non-neutral, while wrong-signed evidence
explains failures retrospectively and requires labeled data.

\section{Related Work} 
%Prior works on decompositional fact-checking and Graph-RAG methods that feature explainability align with the direction of our study.
Our method relates to three lines of work: decompositional fact verification, graph-based RAG, and conflict-aware verification with belief-function combination. We review related work on aspects of the three topics in the following.

\textbf{Decompositional Fact Verification}:
FactScore \cite{min2023factscore} is a fact-checking validation approach that targets factual precision in long-form LLM text generation. Similar to our study, it decomposes facts into their atomic form; however, it does so in sentence form rather than as triples in knowledge graphs. FactScore is complementary to our study as it decomposes claims, but we decompose both claims and evidence graphs.   
Another decompositional approach is \cite{WiCEWikiEntailment}, which decomposes claims into subclaims and assigns entailment labels based on Wikipedia evidence sentences that support a subclaim. \citet{factorfiction} have trained a BERT-based model on domain knowledge to retrieve and reason about the factfulness of scientific statements, where they verify parts of a claim using background facts that relate to them. In contrast to this study, we do not merely decompose and label, but also fuse the decomposed evidence with an explicit belief function that also quantifies conflict and abstention.

\textbf{Graph-based RAGs}:
Several Graph-based approaches provide factual grounding to LLMs by retrieving a related subgraph in the context window. Medical GRAG \cite{MedicalGRAG} retrieves a source subgraph and generates explanations of the medical terms in its response. KG$^{2}$RAG~\cite{KG2RAG} models fact-level relationships among retrieved chunks by utilizing a resource graph. GraphRAG \citep{msgraphrag2024} builds a hierarchical community structure over an extracted graph and answers queries by LLM summarization over the relevant communities. As with the above, the evidence is combined by the language model rather than through an explicit calculus. Path-based methods exploit paths between entities to construct subgraphs that justify an answer, as in \cite{RLKGpath}. These systems surface which subgraph or path supports an answer but delegate the combination of that evidence to an LLM. We instead compute the verdict by explicit belief fusion. FLEEK~\cite{fleek} indicates whether a knowledge graph supports parts of a statement, but neither identifies the specific supporting facts nor quantifies the degree of grounding; our belief masses quantify how strongly the evidence supports, refutes, or leaves the claim uncertain.

\textbf{Conflict-aware Verification:}
AVeriTeC \citep{schlichtkrull2023averitec}, a benchmark of real-world claims verified against web evidence, annotates claims with four verdicts: Supported, Refuted, Not Enough Evidence, and Conflicting Evidence/Cherry-picking. While these categories are retained in the AVeriTeC shared task at the FEVER workshop \citep{schlichtkrull2024averitecst,averitec2025}, the last two are among the hardest classes: even the benchmark baseline reports low per-class F1 on the conflicting and not-enough-evidence labels \citep{schlichtkrull2023averitec}, and at least one shared-task system scores zero on them \citep{malon2024papelo}. Approaches to the underlying conflict rely on signals external to the evidence. CONFACT \citep{ge2025confact} resolves it effectively using media source credibility. \citet{han2026evidence} combine model confidence with a conflict detector, showing that confidence alone is insufficient and that document order flips 11-25$\%$ of predictions. Our fusion is complementary, analyzing conflict structurally from the belief masses (Section~\ref{sec:method}). It applies when such external signals are unavailable, as for knowledge-graph triples where source reliability is unclear, and is invariant to evidence order, since the combination is computed as a single $n$-ary
product over all sources rather than by iterated pairwise combination.
The following section details the proposed method.

\section{Evidential Graph Reasoning}
\label{sec:method}
We present \framework, a method for claim verification in which
the verdict is computed by explicit belief-function fusion over
retrieved graph evidence rather than delegated to a language
model. The method first converts evidence documents and the claim into knowledge
graphs, retrieves a claim-relevant subgraph, scores each triple for its
evidential contribution, and fuses these contributions into a verdict. Given a claim and its retrieved subgraph, the method returns one of three outcomes: the evidence
confirms the claim, refutes it, or is insufficient to decide.
%Figure~\ref{fig:workflow} illustrates the components:
\subsection{Evidence Context Construction}
We construct evidence graphs from raw text using LLM-based open
information extraction, with a few-shot chain-of-thought template
that constrains triple structure and output format
(detailed in Appendix~\ref{subsection:appendix:graph_extraction}). Claims are
extracted the same way. To identify claim-relevant subgraphs, we
match entities by cosine similarity between text embeddings,
resolving variants of the same entity and contextualising
matched entities with their neighborhoods
(detailed in Appendix~\ref{subsection:Indirect_Entity_Identification}). The matched entities and their one-hop neighbours form a context graph
$G_{\text{ctx}}=(V,E)$, which we prune to a connected subgraph using
All-Steiner-trees minimization.

\subsection{Graph Belief Function}
This section details \textit{graph belief function} (\textbf{GBF}),
a reasoner grounded in Dempster--Shafer theory that estimates
claim plausibility from a set of triples. The belief-function
formulation represents \emph{ignorance} explicitly, as mass that
commits to neither verdict, so the NEI outcome arises from the
fusion rather than from a tuned threshold. Under Yager's rule this
mass absorbs both weak evidence and balanced disagreement, a
conflation we return to in Section~\ref{sec:analysis}. GBF
comprises two key concepts.
%in the fact-checking workflow; as shown in Figure~\ref{fig:workflow}, it applies to both workflows. 
%From that, we develop a formal model to support and validate LLMs and to provide an explainable estimation of plausibility. 
%for quantifying uncertainty in factual judgment. We refer to this \method,
%Given the most related triples from a knowledge graph to a user query. From that, we develop a formal model to support and validate LLMs and to provide an explainable estimation of plausibility. 
%As part of EG-RAG,
%In the following, we first define the mathematical foundations of \method
%and then present the main components of our proposed EG-RAG approach.
% We define the two key concepts of this approach below.
%quantify the uncertainty of LLM inference
%key concept 1
\input{concept1_v4}
%key concept 2
%\input{concept2_v4}
%\input{concept2_v5}
\input{concept2_v5_1}
% concept2_v3 added tampering to baysian infernce in the initial version
% concept2_v4 replaces baysian inference with DST
%confidence in reliability.
%{write formal definition with continuous spectrum values}
% degree to which they confirm or reject one another. 
%plausibility as a vector. Polarity is not an angle, but a magnitude as a size
\section{Evaluation}
We first describe the experimental setup, then report results
across four benchmarks and analyse where symbolic fusion helps.

\subsection{Experimental Setup}
\textbf{Datasets.} AVeriTeC~\cite{schlichtkrull2023averitec} is a
real-world fact-checking dataset used in the AVeriTeC shared task at
the Seventh FEVER workshop~\cite{schlichtkrull2024averitecst}. We use
the shared-task knowledge store\footnote{\url{https://huggingface.co/chenxwh/AVeriTeC},
folder \texttt{data\_store/knowledge\_store/train}.}, which supplies raw
web documents retrieved with the Google Search API, so that evidence
must be located in heterogeneous, incomplete, and noisy text documents. The dataset contains $4{,}568$ real-world claims from $50$ fact-checking
organisations, annotated as \textit{Supported}, \textit{Refuted},
\textit{Not Enough Evidence}, or \textit{Conflicting
Evidence/Cherry-picking}. For evaluation, \textsc{Supported}, \textsc{Refuted}, and \{\textsc{Not Enough Evidence}, \textsc{Cherry-picking}\} map to \textsc{Confirmed}, \textsc{Rejected}, and \textsc{Insufficient Evidence}, respectively. %Rather than the curated training split with sentence-level evidence, we use the \textit{Evidence Collection} subset, which supplies raw source documents, so that evidence must be located in heterogeneous, incomplete, and noisy text rather than read off curated sentences. 
Each claim carries
three document types, which we treat as three benchmarks of
increasing difficulty. \emph{Answer} is a short passage addressing
the claim directly, though possibly partial. \emph{Gold} is a
document related to the claim, containing noisy and sometimes
conflicting content. \emph{Docs} comprises four background
documents per claim, of which we retain the first $12{,}000$
characters each, so that pure-noise sources are present. We use
the first $1{,}200$ claims from the train split, comprising roughly $14.6$M input
tokens and about $95$M after graph construction and Wikidata
enrichment. Per-mode counts differ because some claims lost their
evidence to missing values or extraction failures on noisy
documents, leaving $588$, $787$ and $1{,}041$ claims for Gold,
Answer and Docs. PubHealth~\cite{pubhealth} contains $11{,}832$
public-health claims spanning biomedical science and healthcare
policy, each with a resource document that may support, refute, or
leave the claim inconclusive. We use the first $1{,}230$, of which
$1{,}166$ survive extraction and retrieval; the corpus is
approximately $3.2$M tokens, rising to $32$M processed. All
systems, including the baselines, are evaluated on the same
surviving claims within each mode.

\paragraph{Metrics.} We report accuracy, the fraction of claims whose
predicted verdict matches the human label, and macro-F1, the unweighted
mean of per-class F1 over \textsc{Confirmed}, \textsc{Rejected}, and
\textsc{Insufficient Evidence}, so that the minority
\textsc{Insufficient Evidence} class counts equally. For standalone
fusion (Table~\ref{tab:pure_ablation}) we also report the commit rate,
the share of claims receiving a polar verdict, and compute both
metrics on committed claims only.

\paragraph{Extraction and matching statistics.}
Claims for which retrieval returns no matched triples are still
scored, since standalone H-GBF returns NEI on the empty hierarchy
and the full decoder defers to the Vanilla-LLM prior.
Claim-similarity matching at $\tau{=}0.60$ removes $87$--$88\%$ of
extracted triples on Gold and Docs but only $13\%$ on Answer,
whose evidence is written in direct response to the claim.
Coverage, the fraction of claims retaining at least one matched
triple, is $99.7\%$ on Answer and $95.7\%$ on PubHealth but falls
to $84.4\%$ on Docs. Full statistics are in
Appendix~\ref{app:pipeline_stats}.

\paragraph{Implementation details.}
\label{sec:implementation}
We extract evidence graphs with GPT-4.1~\cite{openai_gpt41_2025} using a few-shot chain-of-thought template (detailed in Appendix~\ref{subsection:appendix:graph_extraction}). A comparison with Qwen3.5-397B~\cite{qwen3.5} on a common evidence set shows that the latter matches or exceeds GPT-4.1 on five of six extraction-quality diagnostics. We therefore chose GPT-4.1 for API stability rather than extraction quality (Appendix~\ref{extraction_Analysis})\footnote{We release the
knowledge graphs generated in our experiments.} For verification
we compare GPT-4.1, Gemma-4-31B-it~\cite{gemma42026}, and Llama-3.3-70B-Instruct~\cite{meta2024llama3}.
Evidence triples are retrieved when either endpoint entity is
semantically similar to a claim entity, using Qwen3-Embedding-0.6B at $\tau{=}0.60$, chosen from $\{0.5, 0.6, 0.7\}$ as the best coverage/accuracy trade-off; this matches surface variants such as ``the largest ocean'' and ``the Pacific''. We use the approximate all-Steiner-trees implementation of \texttt{steinernetpy}~\cite{sadeghi2025steinernetpy}. For the
text-based baseline we use FAISS~\cite{faiss} with the same
embedding model and threshold used for entity matching; for the
graph-based baseline we adapt the summarisation stage of
GraphRAG~\cite{msgraphrag2024} to our Steiner-pruned subgraph, so
that both baselines consume the same retrieved evidence. Root-level filtering is set per benchmark from the evidence budget: $k{=}0$ (disabled) on Answer ($5.3$ matched triples per claim) and
PubHealth, whose pools are small, $k{=}1$ on Gold, and $k{=}4$ on Docs ($92.2$), matching the four documents retrieved per claim. Sensitivity to $k$ is reported in Appendix~\ref{app:topk_ablation}, and
computational cost and hardware in Appendix~\ref{app:compute}.
These configurations are held fixed throughout the evaluation
that follows. %whose pools are small enough that filtering removes usable evidence

\subsection{Experiments}
This section first characterizes what the retrieved evidence contains, since this determines what any fusion method can recover, and then
compares the proposed method against retrieval-based and parametric
baselines across the four benchmarks.

\paragraph{Evidence quality and noise level.}
Table~\ref{tab:evidence_quality} (summarised in Figure~\ref{fig:evidence_pies}) reports two properties of the
retrieved evidence that constrain what any fusion method can
recover. The first is the proportion of matched retrieved triples carrying
no polarity, which contribute no directional information: $85.1\%$
on Gold and $91.6\%$ on Docs, against $59.1\%$ on Answer.
Directional signal is thus present in under a tenth of the
retrieved evidence on the two densest benchmarks. The second is the proportion of claims for which retrieved triples oppose the gold label more often than support it. This affects
refuted claims across all four benchmarks, ranging from $18.1\%$
on Answer to $49.7\%$ on PubHealth, where nearly half of refuted
claims are supported by the majority of their retrieved evidence.
The proportion is higher still for claims labeled
not-enough-evidence ($67$--$93\%$), which by definition should
carry no directional evidence, yet for which retrieval returns
polar triples in most cases. The neutral-triple rate and polar coverage are observable without labels, but whether polar evidence is wrong-signed is only knowable retrospectively from labeled data.
%Neither condition is recoverable from
%the evidence alone.%, and both motivate the deferral mechanism in
%H-GBF. % (full).
\begin{table}[t]
\centering
\small
\begin{tabular}{lrrrr}
\toprule
 & \textbf{Neutral} & \multicolumn{3}{c}{\textbf{Misleading claims (\%)}} \\
\cmidrule(lr){3-5}
\textbf{Benchmark} & \textbf{triples (\%)} & CONF & REJ & NEI \\
\midrule
Gold      & 85.1 & 3.3 & 34.6 & 82.4 \\
Answer    & 59.1 & 5.4 & 18.1 & 67.0 \\
Docs      & 91.6 & 7.9 & 33.5 & 74.5 \\
PubHealth & 62.7 & 3.9 & \textbf{49.7} & \textbf{93.1} \\
\bottomrule
\end{tabular}
\caption{\small Noise level per benchmark: percentage of neutral
matched triples ($E_i{=}0$) and of claims with misleading evidence.
For \textsc{CONF}/\textsc{REJ}, a claim is misleading if its majority
retrieved polarity opposes the gold label; for \textsc{NEI}, if its
majority polarity is non-neutral.}
%\emph{Misleading} is the share of claims in that class whose retrieved triples oppose the gold label more often than they support it.
%Evidence quality per benchmark. \emph{Neutral} is the
%share of matched triples with $E_i{=}0$. For \textsc{CONF} and \textsc{REJ}, \emph{misleading} denotes the fraction of claims whose majority retrieved polarity opposes the gold label. For \textsc{NEI}, it denotes the fraction with a non-neutral majority polarity.
\vspace{-3mm}
\label{tab:evidence_quality}
\end{table}
\begin{table*}[t]
\centering
\resizebox{\textwidth}{!}{%
\begin{tabular}{lcccccccc}
\toprule
 & \multicolumn{2}{c}{\textbf{Gold} ($n{=}588$)}
 & \multicolumn{2}{c}{\textbf{Answer} ($n{=}787$)}
 & \multicolumn{2}{c}{\textbf{Docs} ($n{=}1{,}041$)}
 & \multicolumn{2}{c}{\textbf{PubHealth} ($n{=}1{,}166$)} \\
\cmidrule(lr){2-3} \cmidrule(lr){4-5} \cmidrule(lr){6-7} \cmidrule(lr){8-9}
\textbf{Method}
 & Acc & mF1 & Acc & mF1 & Acc & mF1 & Acc & mF1 \\
\midrule
Vanilla-LLM (GPT-4.1)                & 68.03 & \textbf{53.84} & 72.17 & 54.22 & \textbf{70.22} & \textbf{52.69} &  67.07 & 56.45 \\
RAG (raw text)                 & 56.46 & 51.72 & 61.75 & 55.75 & 54.66 & 50.19 & 66.64 & \textbf{59.51} \\
GraphRAG (adapted-summary)             & 49.15 & 43.49 & 52.73 & 48.02 & 24.11 & 19.69 & 51.89 & 50.48 \\
\midrule
H-GBF (full, ours) & \textbf{68.88} & 51.06 & \textbf{75.73}$^{\dagger}$ & \textbf{55.90} & 69.74 & 52.14 & \textbf{67.75} & 54.03$^{\ddagger}$ \\

\bottomrule
\end{tabular}}
\vspace{0.4em}
\caption{ \small Accuracy / macro-F1 (\%) with
GPT-4.1 across four benchmarks. Best per column in bold. 
All methods produce their verdict via an LLM. H-GBF results use
retrieval threshold $\tau{=}0.60$, Shafer discounting on compound
BBAs, and the per-benchmark root top-$k$ of
Section~\ref{sec:implementation}. 
$^{\dagger}$/$^{\ddagger}$: H-GBF significantly above/below Vanilla-LLM
(paired bootstrap, $95\%$ CI excludes zero); all other differences from
Vanilla-LLM are within noise. Against GraphRAG every difference is
significant in H-GBF's favour. Against RAG, H-GBF has significantly
higher accuracy on Gold, Answer and Docs and significantly lower
macro-F1 on PubHealth (Appendix~\ref{app:ci}).
}
\label{tab:main_results}
\end{table*}

Table~\ref{tab:main_results} compares \framework{} against three
baselines that all resolve their final verdict with an LLM, making
the comparison like-for-like on the resolution mechanism.
Vanilla-LLM is GPT-4.1 with no retrieval, and measures what the
parametric prior alone achieves. RAG retrieves raw text
passages by embedding similarity and passes them to the LLM. GraphRAG Adapted-Summary summarises the Steiner subgraph with an LLM before verdict generation. H-GBF (full) fuses the same subgraph through the belief-function
hierarchy and defers to the Vanilla-LLM prior on abstention
(Section~\ref{par:decoder}). The fusion component in isolation,
together with additional triple-based baselines, is reported in
Table~\ref{tab:pure_ablation}. Here $n$ is the number of claims in each evaluation set. All systems are evaluated on the same claims within a benchmark,
including those for which retrieval returns no matched triples. For
such claims the fusion receives no evidence and assigns all mass to
$\Theta$. In Table~\ref{tab:main_results}, H-GBF (full) defers them to the
Vanilla-LLM prior, whereas in Table~\ref{tab:pure_ablation}
standalone GBF and H-GBF output \textsc{Insufficient Evidence}, and
such claims are excluded from committed accuracy and macro-F1.

The pattern across the four benchmarks is mixed and tracks
retrieval quality rather than method. H-GBF (full) gives the
highest accuracy on Gold, Answer and PubHealth, exceeding the parametric
baseline by $0.85$, $3.56$ and $0.68$ points, and on Answer it also
achieves the best macro-F1. On Docs it falls below
Vanilla-LLM on both metrics ($-0.48$ accuracy). Thus the benefit is selective: the fusion improves accuracy when directional evidence is usable, while macro-F1 remains sensitive to class imbalance and deferral behavior. %this is given in diagnoses:
%Part of this deficit comes from how masses are converted to verdicts %rather than from the fusion itself: scaling $m(\Theta)$ before the %$\arg\max$ recovers $6.3$ and $4.1$ macro-F1 points on these two %benchmarks, bringing Docs to parity with the parametric baseline %(Details in Appendix~\ref{app:cost-sensitive}).

RAG loses accuracy to the parametric prior on every
benchmark but attains the best macro-F1 on PubHealth ($59.51$),
where the class distribution is most skewed.
GraphRAG (adapted-summary) is weakest throughout and degrades
sharply on Docs ($24.11\%$ accuracy), where the retrieved subgraph
is largest and least directional. We analyse this dependence on
evidence quality in Section~\ref{sec:analysis}.

% ===========================================================================
% Fusion-family ablation: Flat-DST is GBF → Stand-alone H-GBF → full, with commit-rate
% D-Pure is LLM-Judge(on triples)
% ===========================================================================
\paragraph{Contribution of the fusion layers.}
Table~\ref{tab:pure_ablation} separates what each layer of
structure contributes, holding the input fixed: all three rows
receive the same top-$k$ matched triples per claim and none uses
an LLM fallback. They differ only in how those triples are turned
into a verdict. The first column feeds them to the LLM as text and reads its verdict; it commits on every claim, having no abstention channel. The second constructs an L2 BBA per triple and combines them at the root by Yager's rule, without compound operators. The third adds the compound layer before root fusion. Both fusion methods abstain when the fused root places its argmax on $\Theta$, so their accuracies are conditional on committing. The commit rates indicate a row with lower
accuracy but much lower commit rate may be a higher-precision
decoder that declined to guess.

The comparison of Belief fusion against the LLM judge shows
the benefit of structured aggregation over raw retrieval-conditioning on identical evidence, where the LLM judge commits on all counts and is correct on $20.6\%$ of Docs claims, while flat fusion commits on a third and is correct on $55.1\%$ of those. The comparison of the hierarchical layer against flat fusion shows the compound operators' effect, which is largest on Docs. There, the commit rate rises from $32.9\%$ to
$55.6\%$ and committed accuracy increases from $55.10$ to $70.98$. However, on PubHealth the hierarchy reduces committed accuracy from $69.03$ to $63.27$, which is consistent with a regime in which structured aggregation over misleading evidence leads to incorrect symbolic commitments.
%The LLM-using systems against which the deployed method is
%measured appear in Table~\ref{tab:main_results}.

%\begin{table}[t]
%\centering
%\caption{Decoders on identical matched-triple input, without LLM
%fallback. Accuracy / macro-F1 (Commit\%); fusion-row accuracies
%are conditional on committing.}
%\label{tab:pure_ablation}
%\resizebox{\columnwidth}{!}{%
%\begin{tabular}{lcccc}
%\toprule
%\textbf{Variant} & \textbf{Gold} & \textbf{Answer} & %\textbf{Docs} & \textbf{PubHealth} \\
%\midrule
%LLM judge (triples) & 42.18 / 39.24 (100) & 53.11 / 49.26 (100) %& 20.56 / 16.55 (100) & 45.88 / 46.57 (100) \\
%\midrule
%GBF (flat)          & 70.31 / 47.78 (38.9) & 80.32 / 53.89 %(47.1) & 55.10 / 38.70 (32.9) & 69.03 / 46.64 (58.1) \\
%H-GBF               & 73.37 / 47.00 (65.1) & 83.56 / 54.03 %(54.9) & 70.98 / 37.97 (55.6) & 63.27 / 45.63 (55.6) \\
%\bottomrule
%\end{tabular}}
%\end{table}

\subsection{Analysis}
\label{sec:analysis}
%\paragraph{Attribution against LLM judgment.}
%Table~\ref{tab:pure_ablation} shows that, on identical retrieved triples, belief-function
%aggregation is a selective and auditable decoder with higher accuracy on
%committed claims than the LLM judge.
%On identical triples, the language model commits on every claim
%and reaches $20.6\%$ accuracy on Docs, whereas the fusion commits
%selectively and is correct on $55.1\%$ of the claims it accepts
%(Table~\ref{tab:pure_ablation}). Replacing the judgment step
%with belief-function aggregation therefore does not trade
%accuracy for auditability where evidence is informative: on
%Answer and Gold, the full system exceeds the parametric baseline
%on accuracy while exposing which triples produced each verdict.

\paragraph{Diagnostics.}
We tested whether the results are driven by source dependence,
conflict handling, or the decision rule. Because belief-function
products assume distinct bodies of evidence, duplicated triples
can inflate support; we evaluated cosine discounting and cluster
deduplication of near-duplicates, and neither improved macro-F1,
whereas per-polarity root filtering did, indicating that count
inflation is better controlled by limiting the number of fused
sources than by attenuating each one. In addition, Yager's rule conflates
conflict with ignorance: an unnormalized conjunctive variant
separates them measurably on PubHealth, where conflict is most
prevalent ($d{=}0.42$), but not on the other three benchmarks, and
yields no decision rule that improves macro-F1. Finally, scaling
$m(\Theta)$ before the $\arg\max$ recovers macro-F1 on Docs and
PubHealth, but chiefly by increasing deferral rather than by
improving the fused verdict, so we retain the unweighted rule;
the pignistic transform and plausibility are unsuitable here since
both remove the abstention channel. Full results are in
Appendices~\ref{app:topk_ablation},
\ref{sec:conflict_appendix} and~\ref{app:cost-sensitive}.

\paragraph{Choice of deferral rule.}
The full system defers to $\pi_{\text{LLM}}$ on every abstention
rather than gating on the type of abstention. This is because
ignorance-driven abstentions outnumber conflict-driven ones by
$3$--$6{:}1$ on the deferred subset, and $\pi_{\text{LLM}}$
resolves $72$--$79\%$ of them correctly. Conflict-triggered overrides are therefore upper-bounded at below $50\%$ precision under the class prior (detailed in Appendix~\ref{sec:conflict_appendix}).
\begin{table}[t]
\centering
\small
\resizebox{\columnwidth}{!}{%
\begin{tabular}{lccc}
\toprule
\textbf{Benchmark} & \textbf{LLM judge} & \textbf{GBF} & \textbf{H-GBF} \\
\midrule
Gold      & 42.18 / 39.24 (100) & 70.31 / \textbf{47.78} (38.9) & \textbf{73.37} / 47.00 (65.1) \\
Answer    & 53.11 / 49.26 (100) & 80.32 / 53.89 (47.1) & \textbf{83.56} / \textbf{54.03} (54.9) \\
Docs      & 20.56 / 16.55 (100) & 55.10 / \textbf{38.70} (32.9) & \textbf{70.98} / 37.97 (55.6) \\
PubHealth & 45.88 / 46.57 (100) & \textbf{69.03} / \textbf{46.64} (58.1) & 63.27 / 45.63 (55.6) \\
\bottomrule
\end{tabular}}
\caption{\small Standalone verdict inference of GBF and H-GBF without
LLM fallback. Metrics include accuracy / macro-F1 on committed claims (commit rate,
\% of claims committed). Best accuracy and macro-F1 per benchmark in bold.}
\label{tab:pure_ablation}
\end{table}

\paragraph{The effect of misleading evidence.}
On PubHealth, H-GBF slightly improves accuracy over Vanilla-LLM
(67.75 vs. 67.07) but loses macro-F1 (54.03 vs. 56.45). The
misleading-claims column of Table~\ref{tab:evidence_quality} explains this macro-F1 gap. Both systems commit polar verdicts, but by
different routes: Vanilla-LLM can override the face-value polarity
of retrieved facts using parametric knowledge, whereas H-GBF
encodes that polarity into the BBAs and commits by $\arg\max$ over
the fused mass. Where misleading evidence is rare, it matches or
exceeds Vanilla-LLM; where it is common, the fusion commits mass on
wrong-signed evidence, and deferral cannot repair this, since it
fires only when the fusion abstains.
%\paragraph{The effect of misleading evidence.}
%The misleading-claims column of
%Table~\ref{tab:evidence_quality} accounts for the gap on
%PubHealth ($51.15$ against Vanilla-LLM's $56.45$ macro-F1). Both
%systems commit polar verdicts, but by different routes:
%Vanilla-LLM can override the face-value polarity of retrieved
%facts using parametric knowledge, whereas H-GBF encodes that
%polarity into the BBAs and commits by $\arg\max$ over the fused
%mass, applying no language-level knowledge at decision time.
%Where misleading evidence is rare, H-GBF matches or exceeds
%Vanilla-LLM; where it is common, the fusion commits mass on
%wrong-signed evidence. Deferral cannot repair this, since it
%fires only when the fusion abstains, and these are precisely the
%claims on which it commits confidently.
%\paragraph{The effect of absent signal.}
%Docs poses the opposite difficulty: its evidence is not
%misleading but empty, with almost no matched triple carrying
%polarity. Deferring to the parametric prior is the correct
%response, and H-GBF (full) does so on most claims. It nonetheless
%commits polar verdicts on $16.8\%$ of them, and those commitments
%are net-negative ($59$ correct against $86$ wrong, $-2.59$
%accuracy points). Every compound that fires adds polar mass, so
%the fusion produces directional signal even when the evidence
%carries none; the decision rule only determines whether that
%signal is acted on.
\paragraph{The effect of absent signal.}
Docs poses the opposite difficulty: its evidence is not misleading
but empty, with almost no matched triple carrying polarity.
Deferring to the parametric prior is the correct response, and
H-GBF (full) does so on most claims. Docs illustrates sparse directionality rather than net-negative commitment. Although $91.6\%$ of matched triples are neutral, where the hierarchy identifies a subset on which it commits with high precision: standalone H-GBF reaches $70.98\%$ committed accuracy at $55.6\%$ commit rate (Table\ref{tab:pure_ablation}). This does not translate into a full-system gains because the remaining claims mostly defer to an already strong parametric prior, and residual polar commitments do not improve macro-F1. Thus the Docs limitation is insufficient directional coverage, not low committed precision.
Table~\ref{tab:pure_ablation} isolates the decision layer: on
identical retrieved triples, belief-function aggregation achieves
higher committed accuracy than the LLM judge on all four benchmarks,
and higher macro-F1 on Gold, Answer and Docs (tied on PubHealth).

%It nonetheless commits on
%$55.6\%$ of them. Therefore, Docs is not a case where H-GBF makes bad commitments overall. It is a case where the hierarchy can make high-precision commitments on a subset, but the full system still does not beat a strong parametric prior because the evidence is mostly neutral and the remaining decisions do not improve macro-F1.%, and those commitments are net-negative, every compound that fires adds polar mass, so the fusion produces directional signal even when the evidence carries none.

\begin{table}[t]
\centering
\resizebox{\columnwidth}{!}{%
\begin{tabular}{llcccc}
\toprule
 & & \multicolumn{2}{c}{\textbf{Vanilla}}
   & \multicolumn{2}{c}{\textbf{H-GBF (full)}} \\
\cmidrule(lr){3-4} \cmidrule(lr){5-6}
\textbf{LLM} & \textbf{Mode} & Acc & mF1 & Acc & mF1 \\
\midrule
\multirow{4}{*}{\shortstack[l]{Gemma-4-\\31B-it}}
  & Gold      & 64.46 & 48.99 & \textbf{66.67} & \textbf{49.81} \\
  & Answer    & 66.58 & 50.87 & \textbf{71.79}$^{\dagger}$ & \textbf{56.04}$^{\dagger}$ \\
  & Docs      & 64.55 & 49.08 & \textbf{64.84} & 48.72 \\
  & PubHealth & 55.32 & 47.83 & \textbf{57.63}$^{\dagger}$ & 45.50 \\
\midrule
\multirow{4}{*}{\shortstack[l]{Llama-3.3-\\70B}}
  & Gold      & 67.60 & 51.93 & 64.27$^{\ddagger}$ & 48.86$^{\ddagger}$ \\
  & Answer    & 69.17 & 54.32 & \textbf{70.08} & 53.71 \\
  & Docs      & 67.03 & 52.26 & 66.83 & 52.24 \\
  & PubHealth & 62.51 & 49.19 & 61.81 & 46.22$^{\ddagger}$ \\
\bottomrule
\end{tabular}}
\caption{\small \textbf{Cross-LLM results.} Accuracy and macro-F1 for
Vanilla-LLM and full H-GBF with Gemma and Llama (GPT-4.1 in Table~\ref{tab:main_results}).
Bold marks cells where H-GBF exceeds Vanilla on that metric;
$^{\dagger}$/$^{\ddagger}$ mark differences significantly above/below
Vanilla (paired bootstrap, $95\%$ CI excludes zero;
Appendix~\ref{app:ci}). Llama: claims with a valid verdict in both runs.}
\label{tab:cross_llm}
\end{table}
\paragraph{Dependence on the underlying LLM.}
Keeping the GPT-4.1 knowledge graphs fixed, we rerun triple scoring
and group identification with Gemma-4-31B-it and Llama-3.3-70B
(Table~\ref{tab:cross_llm}). With Gemma, H-GBF improves accuracy on
all four benchmarks, significantly on Answer and PubHealth, and
macro-F1 on Gold and Answer. Llama emits compounds for only
2--19\% of claims, versus \(\sim\)96\% for GPT-4.1, so H-GBF largely
reduces to flat fusion and deferral and falls below Vanilla on Gold.
Performance is therefore bounded by the group identifier's
compositional capability. REJ precision on PubHealth remains
statistically indistinguishable across models (57.4\%, 67.3\%,
56.2\%; overlapping 95\% CIs), so lower compound emission does not
inflate false refutations (Appendix~\ref{app:cross_llm}).

\section{Conclusion}
%We presented Evidential Graph Reasoning, a method that computes
%fact-verification verdicts by explicit belief-function fusion over
%knowledge-graph triples. 

We presented Evidential Graph Reasoning, a training-free symbolic alternative to
the LLM-as-judge step in fact checking and LLM validation, which
computes verdicts by explicit belief-function fusion over
knowledge-graph triples. Each triple contributes a basic belief
assignment, compositional operators aggregate these assignments over a
hierarchy, and the system commits only when the fused evidence is
decisive, otherwise abstaining and deferring to the no-retrieval LLM.
Committed symbolic decisions are inspectable at the triple level, while
abstentions are explicit rather than hidden inside an LLM generation
step.
%Across AVeriTeC and PubHealth, H-GBF is more accurate than raw-text
%RAG and adapted GraphRAG in all four GPT-4.1 settings. The gains also
%transfer to Gemma-4-31B-it: H-GBF improves over the
%corresponding parametric baseline in accuracy on all four benchmarks
%and in macro-F1 on Gold and Answer, although gains over the
%no-retrieval LLM remain selective across benchmarks, models, and metrics. Symbolic
%fusion helps when retrieved triples carry usable directional signal,
%but the advantage weakens when the evidence is mostly neutral or
%frequently wrong-signed. Neutral-triple rate and polar coverage provide
%label-free diagnostics of directional signal, whereas wrong-signed
%polarity remains a retrospective, label-dependent diagnostic.

Across AVeriTeC and PubHealth, H-GBF is more accurate than raw-text
RAG and adapted GraphRAG in all four GPT-4.1 settings. On the less noisy Answer and
Gold ($59$--$85\%$ neutral triples), it exceeds RAG by $12$--$14$ and
GraphRAG by $20$--$23$ accuracy points, and on Answer it also
significantly outperforms the no-retrieval LLM, suggesting that data
curation would widen its advantage. The method gains most where parametric
memory is weaker: $5.2$ accuracy and macro-F1 points with
Gemma-4-31B-it on Answer. When noise reaches the level of Docs ($92\%$
neutral triples), the gains over the no-retrieval LLM vanish for all
three models, and where half of the refuted claims carry wrong-signed
evidence, as on PubHealth, macro-F1 falls below that baseline.

As future work, the fusion can be combined with agentic methods that
use a high ignorance mass $m(\Theta)$ as a signal to trigger further
retrieval or tool calls, and commit only once the fused evidence
becomes decisive.
\section*{Limitations}
\label{sec:limitations}
Two aspects of the method bound its applicability.

Yager's rule reassigns conflict mass to the ignorance set, so the
deployed decision rule cannot distinguish an absence of evidence
from strong contradictory evidence using the root masses alone.
Recomputing the pre-redistribution conflict per claim shows this
is not negligible: on PubHealth it averages $0.21$ overall and
$0.72$ on claims carrying evidence in both directions, of which
$79.6\%$ resolve to abstention. An unnormalized conjunctive
formulation separates the two states measurably on that benchmark
($d{=}0.42$) but not on the other three, and no decision rule
built on the separation improves macro-F1 within confidence
intervals.

%The negation-by-absence operator scales its refutation mass by a
%coverage estimate supplied by the language model, and this
%estimate does not discriminate correct from incorrect firings
%(AUC $0.45$--$0.52$). Deterministic alternatives computed from
%graph statistics improve on it on one benchmark only. Results are
%insensitive to the estimate on Gold and Answer and moderately
%sensitive on Docs and PubHealth.

The belief masses are built from language-model polarity scores
that are not calibrated against observed reliability. Therefore, a mass of
$0.8$ does not mean the triple supports the claim in $80\%$ of
such cases. Calibrating them would require a model trained
specifically for triple-level evidential scoring, which to our
knowledge does not exist, and a mapping fitted on one set of
triples offers no guarantee of generalizing to another.

\section*{Ethical Considerations}
Automated fact verification can mislead if its verdicts are taken at
face value. Our method commits confidently when retrieved evidence is
wrong-signed, as on PubHealth, and its belief masses are not
calibrated, so their apparent precision should not be read as
reliability. We see the method as support for human fact-checkers,
whose triple-level traces make errors easier to inspect, not as a
replacement for them. All datasets are publicly released and used
under their original licences.

\section*{Acknowledgements}
We used an AI assistant to help in polishing the writing and writing evaluation
scripts. All code and outputs were reviewed and verified by the
authors, who take responsibility for the content.

\bibliography{references_biblio}

\include{appendix}

\end{document}

%% file: header_file.tex
\usepackage[preprint]{acl}
\usepackage{times}
\usepackage{latexsym}

\usepackage[T1]{fontenc}
\usepackage[utf8]{inputenc}

\usepackage{microtype}

\usepackage{inconsolata}

\usepackage{graphicx}
\usepackage{amsmath}
\usepackage{amsfonts}
\DeclareMathOperator*{\argmax}{arg\,max}
\usepackage{enumitem}
\usepackage{array}
\usepackage{tabularx}

\usepackage[most]{tcolorbox}
\usepackage{booktabs}
\usepackage{multirow}
\usepackage{xcolor}
\usepackage{tikz}
\usepackage{pgf-pie}
\usepackage{multirow}
\usepackage{booktabs}
\usepackage{pgf-pie}
\usepackage{amssymb}

\usepackage{xcolor}
\usepackage{tikz}
\usetikzlibrary{calc}
\usepackage{multirow}
\usepackage{booktabs}

\usepackage{algorithm}
\usepackage{algpseudocode}

\newtcolorbox{promptbox}{
  colback=gray!5,
  colframe=black,
  boxrule=0.5pt,
  arc=2pt,
  left=6pt,
  right=6pt,
  top=6pt,
  bottom=6pt
}

\usepackage{listings}

\lstdefinestyle{json}{
  basicstyle=\ttfamily\scriptsize,
  breaklines=true,
  breakatwhitespace=false,
  columns=fullflexible,
  keepspaces=true,
  showstringspaces=false,
  postbreak=\mbox{\textcolor{gray}{$\hookrightarrow$}\space}
}

\newtcolorbox{promptboxjson}{
  colback=gray!5,
  colframe=black,
  boxrule=0.5pt,
  arc=2pt,
  left=4pt,
  right=4pt,
  top=4pt,
  bottom=4pt
}

\usepackage{algorithm}
\usepackage{algpseudocode}
\usepackage[most]{tcolorbox}
\usepackage{enumitem}

%% file: abstract_v2.tex
In claim verification, retrieval-augmented generation (RAG) reduces hallucination by supplying external context, but the retrieved evidence is combined inside the model's generation, so each fact's influence on the verdict is not represented, and a verdict is returned even when the evidence is weak or conflicting. We study whether structuring that evidence as a knowledge graph (KG) of atomic facts and explicitly modeling each fact's contribution can improve the factual consistency of large language models (LLMs).

We propose Evidential Graph Reasoning, a Dempster–Shafer reasoner over knowledge-graph triples that (i) attributes graded support and refutation to each fact, (ii) fuses them through compositional soft-logic operators, and (iii) abstains and defers when the fused mass supports no verdict. The aggregation is an explicit computation, so each fact's contribution to the outcome is inspectable rather than inferred.

Across AVeriTeC and PubHealth, with three language models, we find a retrieval-binding boundary: symbolic fusion improves accuracy over a strong no-retrieval baseline only when retrieved triples carry directional signal. High neutral-triple rates and, retrospectively, wrong-signed evidence explain when this advantage disappears.
%Across AVeriTeC and PubHealth, with three language models, our central finding is a retrieval-quality boundary: symbolic fusion improves over a strong no-retrieval baseline only when retrieved evidence carries directional signal, a regime identifiable from the fraction of polarity-neutral triples and the fraction opposing the true label. When evidence is weak, the method abstains and defers; when it is confidently wrong-signed, it faithfully propagates the incorrect polarity and its advantage disappears.
%Finally, we show that Yager's rule aliases conflict with ignorance, while a conflict-preserving variant partially restores this distinction on the most conflict-heavy benchmark, clarifying the method's abstention limits.
%Across AVeriTeC and PubHealth, with three language models, our central finding is a retrieval-binding boundary: symbolic fusion improves on accuracy over a strong no-retrieval baseline where retrieved evidence carries directional signal, and the regime is identifiable from two properties of the retrieved evidence, the fraction of triples carrying no polarity and the fraction opposing the true label.
%Where evidence is weak, the method abstains and defers; where it is confidently wrong-signed, the fusion encodes that polarity faithfully and its advantage disappears. We further show that Yager's rule aliases conflict with ignorance, and that a conflict-preserving rule partially recovers the distinction on the most conflict-heavy benchmark, which we report as a diagnosis of the method's abstention limit.

%% file: concept1_v4.tex
\paragraph{Key Concept 1: Evidential Polarity}
\label{sec:concept1}
Rather than treating factual relations as binary, we model the relation
between a claim and an evidence triple with two scores capturing evidential direction, 
directness, and the relation strength. For each evidence triple $i$, assign a polarity on a five-point scale:
\[
  E_i \in \{-2,-1,0,+1,+2\},
\]
where $+2$ denotes direct support, $+1$ indirect support, $0$ no
directional evidence, $-1$ indirect refutation, and $-2$ direct
refutation. Each triple additionally receives a weight
\vspace{-0.5\baselineskip}
\[
  W_i \in [0,1],
\]
giving the degree to which the triple supports or refutes the
claim, independently of whether that support is direct or
indirect. Note that $W_i$ is a property of the evidential relation itself,
not the language model's confidence in its own labelling.

%% file: concept2_v5_1.tex
% ===========================================================================
% Key Concept 2: Unified Evidential Plausibility Estimation
% COMPLETE REPLACEMENT — fixes L1→L2, drops QCD, adds H-GBF
% ===========================================================================

\paragraph{Key Concept 2: Unified Evidential Plausibility Estimation}
\label{sec:concept2}
We define a claim's plausibility as a function of the collective
evidential support and refutation provided by the retrieved triples,
thereby generalizing from individual triple-level polarity estimation to
subgraph-level evidential reasoning through opinion fusion grounded in
Dempster--Shafer Theory (DST)~\cite{Dempster,shafer1976}.

\paragraph{Evidential opinion fusion.}
For each graph-derived triple $i$ with polarity $E_i \in \{-2,-1,0,+1,+2\}$ and weight $W_i \in [0,1]$ defined in
Key Concept~1, we construct a Basic Belief Assignment (BBA) $m_i$, a
mass function over the power set $2^\Theta$, where the frame of
discernment $\Theta = \{C, R\}$, with $C$ denoting \textit{Confirmed}
and $R$ denoting \textit{Refuted}:
\vspace{-0.5\baselineskip}
\[
\begin{aligned}
m_i(\{C\})   &= \Bigl(\tfrac{\max(E_i,0)}{2}\Bigr)^2 W_i,\\
m_i(\{R\})   &= \Bigl(\tfrac{\max(-E_i,0)}{2}\Bigr)^2 W_i,\\
m_i(\{C,R\}) &= 1 - m_i(\{C\}) - m_i(\{R\}).
\end{aligned}
\]
%Squaring the normalised amplitude ensures that $n$ indirect triples ($|E_i|{=}1$, each contributing $m{=}\tfrac{1}{4}W_i$) cannot outweigh a single direct one ($|E_i|{=}2$, contributing $m{=}W_i$), making the BBA more conservative for partially-evidenced triples;

Graphs from noisy documents contain many weak, indirect matched
triples ($|E_i|{=}1$, mean $W_i \in [0.36, 0.51]$;
Appendix~\ref{app:pipeline_stats}). Under a linear construction, their
accumulated mass pushes the fusion toward a verdict. Squaring the
normalised amplitude makes indirect evidence four times weaker than
direct evidence without changing $W_i$, so the fusion is more likely to
abstain when the evidence is mainly indirect. We refer to this as the
\emph{L2 construction}. A linear amplitude (L1) performs on par on Gold and Answer but lowers accuracy and macro-F1 on Docs by $2.1$ and $3.7$ points and accuracy on
PubHealth by $1.9$ points, as it doubles the standalone commit rate on
Docs (Appendix~\ref{app:l1_l2}).

The ignorance element $\{C, R\}$ represents uncertainty over the full frame of discernment and captures evidence that is too weak, indirect,
or ambiguous to commit belief to either verdict. Neutral triples
($E_i{=}0$) yield $m_i(\{C,R\}){=}1$ and contribute only uncertainty
in the fusion, while indirect evidence yields a larger ignorance mass,
reflecting its limited informativeness.

\paragraph{Combination and verdict.}
We adopt Yager's rule~\cite{yager1987}, which reassigns
conflicting mass to the ignorance set $\Theta$ rather than
normalising it away as in Dempster's rule. This avoids the
counterintuitive amplification that normalisation produces under
high conflict, at the cost of conflating conflict with ignorance
in $m(\Theta)$; we examine this trade-off in
Appendix~\ref{sec:conflict_appendix}. We apply the rule in
$n$-ary batch form, taking the products $s_C$, $s_R$, $s_\Theta$
over all sources simultaneously and reallocating the total
conflict once at the root. Iterated pairwise application of Yager's rule is commutative but not associative, since the reallocation occurs at each step; the batch form used here is
invariant to the order of its inputs. Unlike summing signed masses, which has no ignorance channel and
needs a tuned threshold to abstain, Yager's rule abstains through $m(\Theta)$ without one (Appendix~\ref{app:summation}).

Defining
\vspace{-0.5\baselineskip}
\begin{align*}
s_C      &= \prod_{i}\bigl(m_i(\{C\})+m_i(\{C,R\})\bigr), \\
s_R      &= \prod_{i}\bigl(m_i(\{R\})+m_i(\{C,R\})\bigr), \\
s_\Theta &= \prod_{i} m_i(\{C,R\}),
\end{align*}

and, by inclusion--exclusion, the conflict mass
$K = 1 - s_C - s_R + s_\Theta$ on the empty set, the fused opinion
assigns $s_C - s_\Theta$ to $\{C\}$, $s_R - s_\Theta$ to $\{R\}$,
and $s_\Theta + K$ to $\{C,R\}$. The verdict is
$\hat{y} = \argmax(m(\{C\}), m(\{R\}), m(\{C,R\}))$, so NEI arises
without a tuned threshold from evidence that is either too weak to
commit or mutually contradictory. The product form assumes independent sources, which retrieved evidence does not always satisfy. We explore the effect of mitigations we tested in Section~\ref{sec:analysis}.

%and, by inclusion--exclusion, the conflict mass
%$K = 1 - s_C - s_R + s_\Theta$ assigned to the empty set, the fused
%opinion is 
%\vspace{-0.5\baselineskip}
%\begin{align*}
%m_{1:n}(\{C\})   &= s_C - s_\Theta, \\
%m_{1:n}(\{R\})   &= s_R - s_\Theta, \\
%m_{1:n}(\{C,R\}) &= s_\Theta + K,
%\end{align*}
%with $m_{1:n}(\{C\}) + m_{1:n}(\{R\}) + m_{1:n}(\{C,R\}) = 1$.
%The verdict is assigned by
%$\hat{y} = \argmax_{k \in \{C,\,R,\,\mathrm{NEI}\}} v_k$, where
%$v_C = m_{1:n}(\{C\})$, $v_R = m_{1:n}(\{R\})$, and
%$v_{\mathrm{NEI}} = m_{1:n}(\{C,R\})$. The \textit{NEI} verdict arises
%without tuned decision thresholds, from evidence that is either too weak to commit or mutually contradictory, both of which accumulate mass on
%$\Theta$.

% -------------------------------------------------------------------
% H-GBF: Hierarchical extension
% -------------------------------------------------------------------
\paragraph{Hierarchical evidential fusion (H-GBF).}
The flat graph belief function (GBF) described above treats all retrieved 
triples as independent evidence sources of equal structural standing. Usually, knowledge graphs include
compound logical patterns that a single-level Yager product cannot represent.
We consider patterns such as conjunctive
support, causal chains, temporal ordering and negation-by-absence.
We generalise the fusion to become attentive to these patterns by extending it
to a \emph{hierarchical valuation
network}~\cite{shenoy1989,shenoy1990}, yielding what we call \textbf{Hierarchical GBF} (H-GBF).

H-GBF arranges the BBAs into a rooted directed acyclic graph.
Leaves are atomic triples carrying the L2 BBAs defined above.
Compound nodes $\varphi_1,\dots,\varphi_m$ are propositions
identified by an LLM group identifier, each with a type 
from $\{\textsc{conjunction},\allowbreak
\textsc{chain},\allowbreak \textsc{temporal},\allowbreak
\textsc{aggregation},\allowbreak
\textsc{negation\_by\_absence}\}$ and a confidence
$\gamma_\varphi \in [0,1]$. A leaf may be a child of
more than one compound, so the structure is a DAG rather than a
tree. The root is the claim node, obtained by Yager combination
over all compound BBAs plus any orphan leaves. The flat pipeline
is the degenerate case with no compounds.

\paragraph{Compositional operators.}
Each compound $\varphi$ has children $\{c_1,\dots,c_l\}$ and a
type-specific operator computing a consistency bound
$\tilde{m}_\varphi$ from their BBAs (Table~\ref{tab:operators}).
Conjunction requires joint support and breaks under a single
refutation; chain propagates the weakest positive link; temporal
routes mass by an LLM-assessed ordering relation; aggregation
soft-thresholds a count of supporting children; and
negation-by-absence makes a local closed-world inference, emitting
refutation proportional to the absence of support scaled by a
coverage estimate $\kappa$. In each case
$\tilde{m}_\varphi(\{C,R\})$ takes the remaining mass, with the
polar terms rescaled proportionally if they sum above $1$.
Appendix~\ref{app:operators} gives the derivations and parameter
definitions.

\begin{table}[t]
\centering
\small
\setlength{\tabcolsep}{3pt}
\begin{tabular}{ll}
\toprule
\textbf{Operator} & \textbf{$\tilde{m}_\varphi(\{C\})$ / $\tilde{m}_\varphi(\{R\})$} \\
\midrule
Conjunction & $\prod_i m_i(\{C\})$ \;/\; $1 - \prod_i (1-m_i(\{R\}))$ \\
Chain & $\min_i m_i(\{C\})$ \;/\; $\max_i m_i(\{R\})$ \\
Temporal & $\mu$ \;/\; $0$ (flipped if relation fails) \\
Aggregation & $a$ \;/\; $\bar{r}(1-a)$ \\
Neg.\ by absence & $0$ \;/\; $\kappa(1-\max_i m_i(\{C\}))$ \\
\bottomrule
\end{tabular}
\caption{\small Compositional operators. Where $\mu = \min_i(m_i(\{C\})+m_i(\{R\}))$ , and $a = \sigma(2(\sum_i m_i(\{C\}) - \tau_a))$, and $\bar{r} = \frac{1}{l}\sum_i m_i(\{R\})$.}
\label{tab:operators}
\end{table}

The group identifier also emits a compositional score
$(E_\varphi, W_\varphi)$, yielding a direct BBA
$m_\varphi^{\mathrm{LLM}}$ via the same L2 construction. The
compound's raw BBA mixes this estimate with the operator bound:
\begin{equation}
\begin{aligned}
  \lambda_\varphi &= \gamma_\varphi \cdot \tilde{m}_\varphi(\{C,R\}), \\
  m_\varphi^{\mathrm{raw}}(A) &=
    \lambda_\varphi\, m_\varphi^{\mathrm{LLM}}(A)
    + (1 - \lambda_\varphi)\, \tilde{m}_\varphi(A),
\end{aligned}
\end{equation}
for $A \in \{\{C\},\{R\}\}$. The weight is adaptive: when the
children are uninformative ($\tilde{m}_\varphi(\{C,R\}) \to 1$)
the LLM's compositional estimate dominates; when they already
carry strong polar mass, the atomic evidence prevails, preventing a
compound from overriding a correct atomic verdict. Chain compounds
bypass the mixture, enforcing that a broken link invalidates the
chain regardless of LLM confidence.

\paragraph{Coverage estimate $\kappa$.}
The coverage term in negation-by-absence is computed from the
retrieved subgraph rather than supplied by the language model:
\vspace{-0.5\baselineskip}
\[
\kappa(c) = \min\!\Bigl(1,\ \tfrac{|\{t \in G_{\text{ctx}}(c) : E(t) < 0\}|}{n_{\text{ref}}}\Bigr),
\]
the normalised count of refuting-polarity triples in the subgraph
retrieved for claim $c$, with $n_{\text{ref}}$ a per-model
reference percentile. $\kappa$  is bounded in $[0,1]$ and requires no
additional model call
(Appendix~\ref{app:kappa_gamma_sensitivity}).

\paragraph{Compound discounting.}
Each raw BBA is further attenuated by Shafer's discounting
operator~\cite{shafer1976} using the same confidence:
$m_\varphi(A) = \gamma_\varphi\, m_\varphi^{\mathrm{raw}}(A)$ for
$A \in \{\{C\},\{R\}\}$, with the remainder assigned to
$\{C,R\}$. Applying $\gamma_\varphi$ twice ensures that a
low-confidence grouping contributes mainly ignorance to the root,
regardless of which side of the mixture dominates.

%\paragraph{Root-level top-$k$ filtering.}
%Yager's multiplicative combination overcounts weak same-direction
%sources: twenty orphan leaves at $m(\{C\}){\approx}0.1$ fuse to
%$1 - 0.9^{20} \approx 0.88$, far beyond what the evidence
%warrants. We therefore retain, among all root-level BBAs, the $k$
%sources with highest $m(\{C\})$ and the $k$ with highest
%$m(\{R\})$, and fuse only these. Applying the filter after
%compounds have synthesised their children preserves compositional
%reasoning while bounding the number of combined sources. 

%\paragraph{Choosing $k$.}
\paragraph{Root-level filtering.}
Repeated fusion of many weak, same-direction BBAs can overemphasize redundant evidence under Yager's combination rule. To mitigate this effect, we optionally filter root BBAs after compound construction. When enabled ($k>0$), we retain the $k$ root BBAs with the highest $m(\{C\})$ and the $k$ with the highest $m(\{R\})$, and fuse only these; otherwise, all root BBAs are fused. 
%Yager's rule saturates under many same-direction sources: twenty
%leaves at $m(\{C\}){\approx}0.1$ fuse to $m(\{C\})\approx 0.88$,
%beyond what the evidence warrants. Root-level filtering suppresses
%this. How much filtering is appropriate depends on how much
%evidence each benchmark supplies, so we set $k$ per benchmark
%(Section~\ref{sec:implementation}) and report its effect in
%Table~\ref{tab:main_results}.

%giving $n^{*}(0.95){\approx}11$. When there are fewer than roughly ten polar sources per claim, the
%fusion is not yet saturated, and filtering discards useful
%evidence. Above this count, filtering suppresses count-inflation.

% Algorithm 1 in text

\paragraph{The H-GBF Verdict assignment.}
\label{par:decoder}
Given a claim's scored triples and its compound hierarchy, H-GBF
evaluates compound BBAs bottom-up by Yager combination, applies
the root-level top-$k$ filter described above, and fuses the
retained sources into a root mass
$\bigl(m(\{C\}),\,m(\{R\}),\,m(\Theta)\bigr)$. The verdict is
$\arg\max$ over the three; when $m(\Theta)$ dominates, the claim
is deferred to the Vanilla-LLM prior $\pi_{\text{LLM}}$, which
sees the claim without retrieved evidence. We write H-GBF for the
fusion verdict alone and H-GBF~(full) for the complete decoder
including this deferral. Deferral is unconditional rather than
gated on the type of abstention; we justify this choice
empirically in Section~\ref{sec:analysis}.

%\paragraph{Targeting source dependence.}
%Yager's product form assumes source independence. To target
%the case that retrieved evidence within a passage or across
%overlapping documents may be dependent, the pipeline layers
%five dependence-aware mechanisms:
%(i) type-specific compound operators
%(conjunction: noisy-AND/OR, chain: min/max, aggregation:
%sigmoid noisy-OR), idempotent under $m_i{=}1$ inputs so a
%repeated child does not amplify the compound's mass;
%(ii) source-agnostic grouping, which assigns triples to
%compounds by semantic proposition rather than source document,
%so cross-document restatements are combined in the same way as
%intra-passage ones;
%(iii) compound Shafer discount by the LLM-emitted
%group-identification confidence $\gamma_\varphi$
%(As described in Compound discounting above);
%(iv) root-level top-$k$ per-polarity filtering
%(Section~\ref{sec:implementation});
%and, as ablation variants, (v) per-triple redundancy handling
%via cosine discounting
%$\alpha_i = 1 - \max_{j<i} \cos(e_i, e_j)$ or cluster-based
%deduplication over the full matched-triple pool.
%Mechanisms (i)--(iv) are active in the deployed configuration;
%their empirical effect is reported in
%Section~\ref{sec:analysis}.

%% file: appendix.tex
\clearpage % or \cleardoublepage
\appendix
\section{Appendix}
\label{appendix}
\begin{figure*}[t]
    \centering
    \includegraphics[width=14.5cm, trim=1 105 1 25,
        clip]{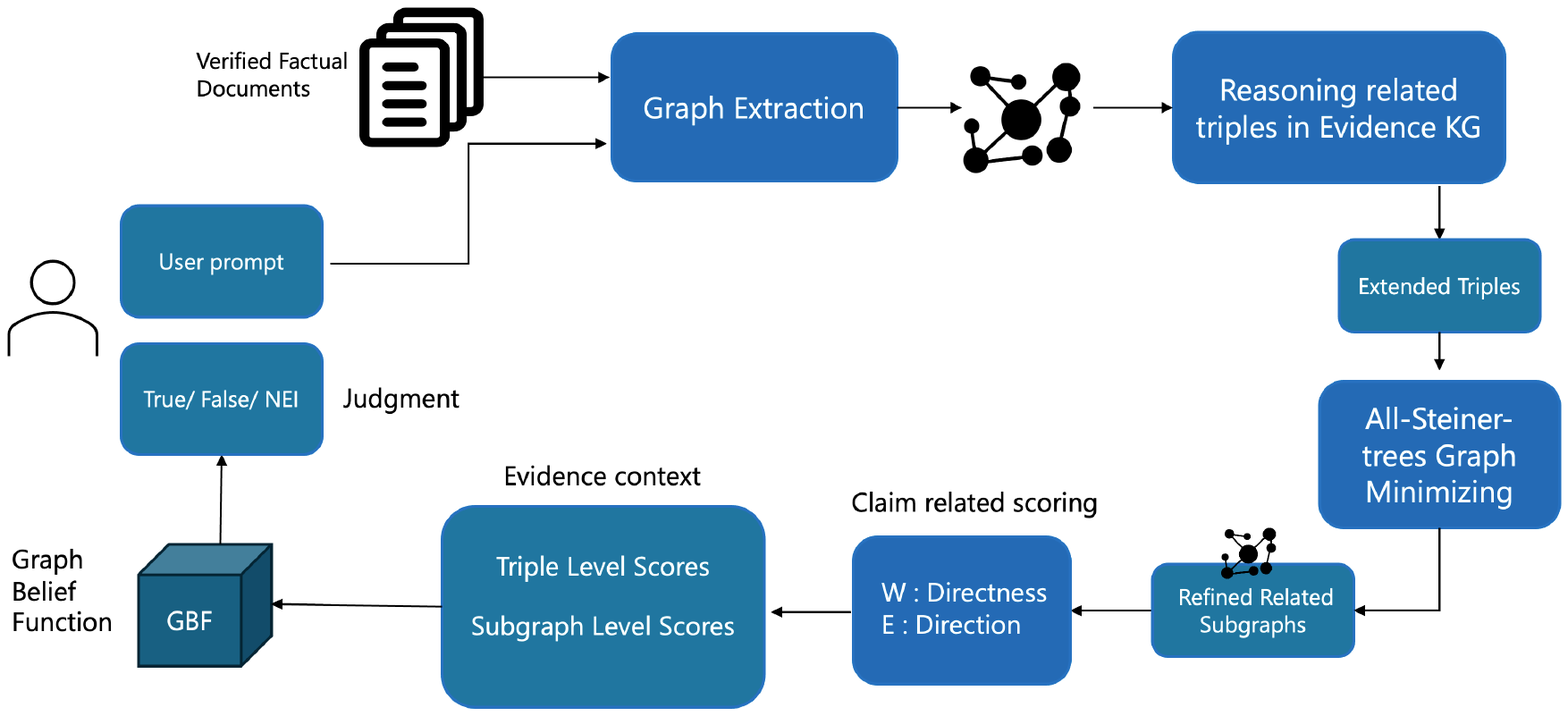}%workflow_with_egbi.png pipeline_explanation.png
    \caption{\small Data processing procedure for fact-checking using a graph extracted from textual resources.}
    \label{fig:workflow}
\end{figure*}

\subsection{Evidence Context Construction Details}
\label{subsection:appendix:graph_construction}
Claims and evidential datasets are often in raw text format; therefore, knowledge graph construction is a basic processing step. This task is usually referred to as Open Information Extraction (OIE) \cite{OIEsurvey}. Neural OIE methods, particularly when trained on test-set data, are more effective than unsupervised OIE methods. However, they are less practical due to their training requirements. We favor using LLMs with few-shot samples, which are more effective than supervised OpenIE methods and are typically trained on a more diverse training set. In experiments of \cite{llmopi}, language models outperformed Rule-based and generation-based methods on OIE2016.

We design an LLM-based extraction procedure with curated example demonstrations that designate correct triple structure and entity relation patterns, including cases where one subject is associated with multiple objects in a sentence (detailed in \ref{subsection:appendix:graph_extraction}).  As shown in Appendix Figure \ref{fig:workflow}, in addition to evidential documents, claims are subject to graph extraction in order to extract their related subgraphs.

To identify subgraphs in the evidence knowledge graph that are relevant to the claims, we match their entities using cosine similarity between the corresponding text embeddings. 
To improve the matching rate and capture implicit and multi-hop relations, we identify identical entities with different names (detailed in \ref{subsection:Indirect_Entity_Identification}) and contextualize the query(claim) entities with neighbours up to two hops away. In addition, we enrich the prompt entities with triples from the Wikidata corpus that describe them.

We match entities between the query graph and evidence graphs by computing cosine similarity between their text embedding representations. The matched entities, together with their one-hop neighbors, form a context graph $G_{\text{ctx}} = (V, E)$ for the claim.

\paragraph{All-Steiner-trees minimization.}
Let the terminal set $T \subseteq V$ be the claim entities together with their matched 
counterparts in the evidence KG (matched via cosine similarity $\geq \tau_{\text{match}}$). Given $(G_{\text{ctx}}, T)$, the all-Steiner-trees algorithm of~\cite{sadeghi2013steiner}, 
computes the union of edges that appear in at least one minimal Steiner tree connecting $T$. 
Unlike the classical Steiner-tree problem, which returns a single minimum-cost tree (NP-hard in general, which is approximated by randomized and heuristic algorithms), 
this aggregation returns a compact subgraph that preserves \emph{all} short multi-hop connections between
terminal nodes while discarding nodes and edges that do not lie on any minimal terminal-connecting path. 
The result is an approximation that is computable in seconds for the graph sizes we encounter 
(see runtime in Section~\ref{sec:implementation}). 
We further prune the result to the two-hop neighborhood around the claim entities, 
yielding the refined evidence context used by the GBF reasoner.

\subsection{LLM-guided Graph Extraction}
\label{subsection:appendix:graph_extraction}

To construct knowledge graphs from textual claims and evidence documents, we employ an LLM-guided extraction procedure that converts unstructured text into a graph that consists of a set of triples in the form $(subject,\ relation,\ object)$. 

The extraction procedure first instructs the model to perform named entity recognition (NER) and to restrict the subject and object of each triple to named entities. This constraint reduces ambiguity by ensuring that graph nodes correspond to identifiable entities rather than arbitrary noun phrases. The template further enforces a strict output schema in which multi-word entities are normalized by joining tokens with underscores, enabling direct serialization of triples into N-Triples graph format. Each triple is returned on a separate line and terminated with a period to maintain compatibility with downstream graph processing.

To improve extraction reliability, the template incorporates curated demonstrations that illustrate correct triple structures as well as counterexamples highlighting common extraction errors. These examples guide the model toward producing structurally valid triples and consistent relation patterns. In addition, complex sentences that contain multiple connected facts are explicitly decomposed into several related triples. Identifiers are introduced when necessary to maintain semantic links between the resulting facts.

Finally, the template includes output constraints requiring the model to return only triples and to output an empty string when the input text is incomplete or empty. These constraints reduce extraneous generations and ensure that the extracted graph adheres to the expected structure. Together, these design elements transform the language model from a free-form generator into a structured information extraction component suitable for large-scale knowledge graph construction.

Figure~\ref{fig:prompt_template1} presents the template used for knowledge graph extraction.

In addition to graph construction, we apply a post-processing step to enforce structural consistency in the generated N-Triples and to ensure that topic entities receive unique identifiers within each graph.

\begin{figure}[t]
\centering
\begin{promptbox}
%\textbf{System Prompt:}
%You are a helpful assistant who answers using only the
%provided context. 

\medskip
\textbf{Prompt Template:}
\scriptsize

%Context:
%{            
Do NER and use that to extract triples in the form of (subject relation object), where the subject and objects are named entities and the relation type, from the text below. Only output triples. Connect words inside them with an underscore instead of a space, and return nothing but the triples in the output. In making entities, keep the numerical explanations with numbers as one unit, for example:

\textbf{Examples}: \{An of example text and graph\}
\\
When a sentence is a series of connected facts, it does not fit in one triple; break it into several triples, but make them related by giving them an ID. 
If an entity name is longer than one word, connect the words with an underscore. Verbs are only in the relation part, and subjects and objects are entities (names). Add other triples in a new line and end each triple with a dot so it can be stored as an .nt file: 

\textbf{Examples}:\{A example text \} 
\\
An extracted graph like this is wrong:
\{wrongly made graph A\}\\
Extracted triples should look like:
\{corrected graph B\}
\\
Again, when a long sentence is a series of two connected facts, it does not fit in one triple; break it into two and use identifiers like the example below: 
\\
\textbf{Examples}:\{More examples of text\}
\\
An extracted graph in this form is wrong:
\{wrongly made graph A\}\\
Extracted triples from this test should look like:
\{corrected graph B\}
\\
Do not give any error message. If a sentence is incomplete or the input is empty, return an empty string.
 
Now do the same for this text below:
%}

\textbf{Input text:} \{Claim or evidence text here.\}

\end{promptbox}
\caption{\small Prompt template used for knowledge graph generation.}
\label{fig:prompt_template1}
\end{figure}

\subsection{Graph Extractions Analyses}
\label{extraction_Analysis}
% ===========================================================================
% Extractor-quality diagnostics: GPT-4.1 vs Qwen3.5-397B on the matched subset
% ===========================================================================
To check whether our choice of extraction model shapes the
downstream results, we compare GPT-4.1 against Qwen3.5-397B under
an identical few-shot chain-of-thought prompt
(Appendix~\ref{subsection:appendix:graph_extraction}). 
Both extractors are large-tier models that consistently follow the
few-shot chain-of-thought prompt templates.
The comparison is restricted to source files that both models
processed in our processing pipeline, indexed by claim ID, and for docs by
topic/document ID, such that per-triple quality is isolated from
run-completion differences. Table~\ref{tab:extractor_quality}
reports six diagnostics over roughly $500$ claims per category.
\emph{Volume} is the mean triple count per source and
\emph{Vocab} the number of distinct predicates, both measures of
extraction yield. \emph{Trivial\%} is the fraction of self-loop
triples ($S{=}O$), which indicate hallucinated structure, and
\emph{EmptyObj\%} the fraction with empty or placeholder objects,
which indicate incomplete facts. \emph{Ent/Triple} is the ratio of
distinct entities to triples: values near $1$ mean each triple
introduces a new entity, producing a fragmented graph, while
values below ${\approx}0.9$ indicate entities are reused across
triples, which is preferable for compound identification.
\emph{Duplicate\%} is the fraction of exact-duplicate $(S,P,O)$
tuples within a source.

Both extractors extract efficiently: The Self-loop rates stay below
$0.7\%$ and empty-object rates below $0.1\%$ in every category,
and entity-to-triple ratios fall in $0.79$--$1.21$, so neither
model is emitting malformed or self-referential structure.

Duplicate rates are low for Answer, Docs, and claim graphs, but are
higher for gold evidence and \texttt{claim\_prompt\_extended}, where repeated
relations are more common. Qwen3.5-397B matches or exceeds
GPT-4.1 on five of the six diagnostics, so extraction quality does
not distinguish the two models at this scale. We use GPT-4.1 in
the main experiments for API stability and reproducible tooling.
%Duplicate rates are under $1\%$ except on \texttt{claim\_prompt\_extended}, a Wikidata-lookup output where repeated \texttt{is\_a} edges are structurally expected rather than an extraction artefact.

\begin{table*}[t]
\centering
\resizebox{\textwidth}{!}{%
\begin{tabular}{lrcccccc}
\toprule
\textbf{Source category} & \textbf{n} &
\textbf{Volume} & \textbf{Vocab} &
\textbf{Trivial\%} & \textbf{EmptyObj\%} &
\textbf{Ent/Triple} & \textbf{Duplicate\%} \\
 & & (tri/src) & (\#preds) & (GPT/Qwen) & (GPT/Qwen) & (GPT/Qwen) & (GPT/Qwen) \\
\midrule
gold\_evidence\_kg        & 431 &  88.7 / \textbf{97.8}  & \textbf{12{,}620} / 12{,}428 &  0.17 / \textbf{0.00} & 0.03 / \textbf{0.01} & 1.008 / \textbf{0.922} &  7.27 / \textbf{5.23} \\
answer\_prompt\_kg        & 424 &   4.9 / \textbf{6.9}   &  1{,}083 / \textbf{1{,}416} & \textbf{0.00} / 0.03 & 0.10 / \textbf{0.00} & 1.209 / \textbf{1.066} &  0.24 / \textbf{0.14} \\
evidence\_kg\_topic (docs)&  52 & 105.1 / \textbf{129.9} &  2{,}466 / \textbf{2{,}837} &  0.49 / \textbf{0.00} & \textbf{0.00} / 0.01 & 1.170 / \textbf{1.079} &  0.04 / \textbf{0.01} \\
claim\_prompt\_kg         & 503 &   3.1 / \textbf{5.6}   &     938 / \textbf{1{,}365}  &  0.26 / \textbf{0.00} & 0.06 / 0.07 & 1.190 / \textbf{0.979} &  0.45 / \textbf{0.11} \\
claim\_prompt\_extended   & 481 &  62.9 / \textbf{103.6} &  1{,}583 / \textbf{2{,}225} &  0.67 / \textbf{0.60} & 0.01 / 0.01 & 0.838 / \textbf{0.787} &  \textbf{8.97} / 10.51 \\
\bottomrule
\end{tabular}}
\caption{\small Extractor diagnostics on the matched-source subset,
reported as GPT-4.1\,/\,Qwen3.5-397B. Higher is better for Volume
and Vocab; lower for Trivial\%, EmptyObj\%, and Duplicate\%;
closer to ${\lesssim}1$ for Ent/Triple. The better value in each
cell is bolded.}
\label{tab:extractor_quality}
\vspace{0.4em}
\end{table*}

\subsection{Details of Graph Reasoning Method}
%\paragraph{Graph Context matching} consists of grounding and context reasoning. 
%\textbf{Grounding} involves matching context with a given prompt/Query, and %3.Reasoning
%\textbf{Reasoning} refers to processing information, possibly logically, deriving conclusions beyond simply retrieving or reporting data. Reasoning involves analyzing the retrieved or grounded information, combining it with existing knowledge, and generating new insights or coherent outputs. This step usually uses the retrieved graph to infer new information or traverse multi-hop paths before answering. \sg{looks good but do we have any refrences for these definitions in ML context. reaonsing for ML must have some specific defnitinos}

\subsubsection{Indirect Entity Identification}
\label{subsection:Indirect_Entity_Identification}
A challenge in graph context matching is the presence of entity name variants such as abbreviations, aliases, or alternative name forms. In addition, entities mentioned in a query may not be explicitly named in the resource documents. For example, in the real-world fact-checking dataset AVeriTeC~\cite{schlichtkrull2023averitec}, Claim 2 concerns Donald Trump; however, the name does not appear in the evidence corpus and is only implied through the phrase \textit{Mr.\ President}. 

Another difficulty arises when an entity is referred to through distinctive attributes or relations rather than by its explicit name. Such attributes, which we refer to as \textit{salient properties}, describe characteristic aspects of an entity that make it identifiable from context.

These phenomena often lead to low recall when entities are matched through exact string comparison between the query and the resource knowledge graph. To address indirect mentions and the use of salient properties, we introduce an \textit{Indirect Entity Identification} step.

This task generates a compact set of highly distinctive $(\textit{relation\_type}, \textit{property\_value})$ pairs associated with a target entity. These pairs are designed to be sufficiently specific so that a human or model can infer the entity even when its name is not explicitly mentioned.

For example, for the entity \textit{Donald Trump}, the generated list may include properties such as: 
\textit{person spouse count: 3}, 
\textit{person signature property: Trump Tower}, 
\textit{person television show: The Apprentice}, 
\textit{person presidential term: 2017–2021}, and 
\textit{person social media platform: Truth Social}. 
Such properties enable the identification of the entity in documents where the name itself does not appear.

We implement this step in two ways. First, we prompt an LLM to generate a set of defining attributes for the entity. Second, we query Wikidata to retrieve additional salient information. These properties are then incorporated as additional KG triples into the query representation. 

Figure \ref{fig:prompt_template_implications} shows the prompt to generate different entity implications. Figure \ref{fig:prompt_template_implications_result} shows an example generated list of properties for the entity "Covid".

\begin{figure}[t]
\centering
\begin{promptbox}
%\textbf{System Prompt:}

%You are a helpful assistant who answers using only the
%provided context. 

\medskip
\textbf{Prompt Template:}
\scriptsize

%Context:
%{

List 10 distinctive properties of the entity I give you, each in one and up to three words. 
            Include the relationship type, e.g. $($country\_{of}, person\_$)$ for each property. Ensure that these properties are unique, specific,
            and descriptive enough to clearly imply the identity of the entity without mentioning the name, even without additional context.
            Each property must be self-sufficient and representative of the entity without relying on other items for clarity.
            Avoid using actions or roles as properties; instead, frame properties to reflect the entity's organizational nature or function.
            If applicable, ensure that the type of entity, such as 'country', is included in the property for clarity. Respond with a comma-separated list: \\
            \{entity list\}
            
            %}

\end{promptbox}
\caption{\small Prompt template used for generating properties for each entity in the claims to cover the indirect mentions of an entity to be used in the extended graph entity matching.}
\label{fig:prompt_template_implications}
\end{figure}

\begin{figure}[t]
\centering

\begin{promptboxjson}

\textbf{JSON Entry:}

\begin{lstlisting}[style=json]
{

  "Covid": [
    "disease_type_viral",
    "pandemic_status_global",
    "health_issue_infectious",
    "transmission_mode_airborne",
    "outbreak_origin_2020",
    "symptom_presence_respiratory",
    "prevention_method_vaccine",
    "global_impact_economic",
    "testing_need_mass",
    "containment_strategy_quarantine"
  ]
}
\end{lstlisting}

\end{promptboxjson}

\caption{\small Generated list of related properties of entity claim in a claim.}
\label{fig:prompt_template_implications_result}

\end{figure}

\subsection{Entity Contextualization:} It involves providing a related information subgraph as a supportive information context about a topic. To address this, KGQA systems and Graph-RAGS typically provide up to a hop-2 neighborhood of reasoned (matching) entities. This approach, while improving factfulness, is limited to small-scale knowledge graph generation because, in large-scale KG extraction, various forms of the same entities arise when the resource documents are large. 

To avoid misinterpretation and mismatches of entities across the global scope of resource documents, we further reason about the query's extracted entities by placing them in a context-rich form, with a summary of other possible matching contexts. This enables the acquisition of unique, contextualized entities without requiring the replacement of their identifiers with unique ID numbers. Our Entity Contextualization steps come in the following: 
%\sg{need to review from here}
As a primitive condition, if an entity is mentioned in text with several alternative shapes, we use only the most complete form. In addition, we add tags and numbers to entities and predicates that are not necessarily unique. 
For example, to connect several triples and to create a unique context for the entity tax\_provisions, which is not inherently unique, we add the $t_i$ tag. So a context for it becomes these triples: 
(tax$\_$provisions$\_$$i_1$, expired$\_$at, end$\_$of$\_$2011)
(tax$\_$provisions$\_$$i_1$, are$\_$scheduled$\_$to$\_$expire$\_$in, next$\_$10$\_$years) (tax$\_$provisions$\_$$i_1$, would$\_$be$\_$extended$\_$through, 2022)

For general names, we concatenate specifying phrases to disambiguate them. We draw on the context of the source material to infer these phrases. For example, the Kaiser Commission is specific enough, so we phrase this triple as: 

(Kaiser\allowbreak\_Commission\allowbreak\_on\allowbreak\_Medicaid\allowbreak\_and\allowbreak\_the\allowbreak\_Uninsured,
published,
Medicaid\allowbreak\_Enrollment\allowbreak\_and\allowbreak\_Expenditures
\allowbreak\_by\allowbreak\_Federal\allowbreak\_Core\allowbreak\_Requirements
\allowbreak\_and
\allowbreak\_State\allowbreak\_Options.)

In addition, we provide a link to the extracted entities to Wikidata entities to enrich the entity context.

\subsection{Details of Triple Scorer Template}

\begin{figure*}[t]
\centering
\begin{promptbox}
%\begin{tcolorbox}%[colback=gray!5, colframe=black!50, boxrule=0.4pt, left=6pt, right=6pt, top=4pt, bottom=4pt, fontupper=\ttfamily\footnotesize\raggedright]
\medskip
\textbf{Prompt Template:}

\scriptsize
You are an expert at evaluating evidence for claims. Your
task is to determine if knowledge graph triples support or
refute a claim.

Claim: \{claim\}

Reference knowledge graph:
\{formatted\_triples\}

For each triple, analyze whether it supports or refutes the
claim. Classify each triple as one of:
\begin{itemize}[leftmargin=1.1em,itemsep=0pt,topsep=1pt]
\item SUPPORTS\_directly: direct evidence strongly supporting the claim (score $+2$)
\item SUPPORTS\_but\_indirectly: indirect evidence partially supporting the claim (score $+1$)
\item NEUTRAL: neither supports nor refutes (score $0$)
\item REFUTES\_but\_indirectly: indirect evidence partially refuting the claim (score $-1$)
\item REFUTES\_directly: direct evidence strongly refuting the claim (score $-2$)
\end{itemize}
Score is the polarity score defined above ($-2$ to $+2$).
Additionally provide a strength level between $0$ and $1$
indicating (the degree) how strongly the triple supports or refutes
($1 =$ very strongly, $0 =$ weakly).

Format your response as:

Analysis:\newline
[analysis of how each triple relates to the claim]

Triple:\newline
Classification: [CLASSIFICATION]\newline
Score: [SCORE]\newline
Strength: [STRENGTH]
\end{promptbox}
\caption{\small Prompt template for the primary triple scorer.
Emits per-triple polarity $E \in [-2, +2]$ and strength
$W \in [0, 1]$ used to construct the L2 BBA.}
\label{fig:prompt_primary_scorer}
\end{figure*}

Figure~\ref{fig:prompt_primary_scorer} details the template used to score triples following Key Concept 1 (\ref{sec:concept1}).

\subsection{Compound-pattern (group) Identifier}

\begin{figure}[!t]
\centering
\begin{promptbox}
%\begin{tcolorbox}%[colback=gray!5, colframe=black!50, boxrule=0.4pt, left=6pt, right=6pt, top=4pt, bottom=4pt, fontupper=\ttfamily\footnotesize\raggedright]
\medskip
\textbf{Prompt Template:}
\scriptsize
You are a fact-checker who evaluates whether GROUPS of KG
triples jointly support or refute a claim through
compositional reasoning. The per-triple scorer has already
looked at each triple in isolation; your job is to find
groups where the COMBINATION of triples carries evidence
that no single triple carries alone.

CLAIM:\newline
\{claim\}

RETRIEVED TRIPLES (numbered from 1). Each triple shows:
\begin{itemize}[leftmargin=1.1em,itemsep=0pt,topsep=1pt]
\item E (polarity, $-2..+2$) and W (strength, $0..1$) from the primary scorer
\item direction: $-1$ (refuting) $|$ $0$ (neutral) $|$ $+1$ (supporting)
\item directness: $0$ (topical) $|$ $1$ (indirect) $|$ $2$ (explicit)
\item relevance: $0$ (topical, silent on assertion) $|$ $1$ (partial) $|$ $2$ (exact match)
\item num\_temp: "na" $|$ "match" $|$ "mismatch" $|$ "partial"
\end{itemize}

NEUTRAL triples (E$=$0) may still form informative
compounds; num\_temp="mismatch" $\to$ refuting temporal;
directness$=$0 $+$ relevance$=$2 $\to$ negation-by-absence
children; directness$=$1 $\to$ conjunction/chain children.

\{triples\_block\}

For each group, emit a compound with:
\begin{itemize}[leftmargin=1.1em,itemsep=0pt,topsep=1pt]
\item \textbf{type}: conjunction $|$ chain $|$ temporal $|$ aggregation $|$ negation\_by\_absence
\item \textbf{children}: list of 1-based triple indices
\item \textbf{polarity\_hint}: "supports" $|$ "refutes"
\item \textbf{score}: compositional E in $[-2, +2]$
\item \textbf{strength}: compositional W in $[0, 1]$
\item \textbf{rationale}: 1-2 sentences
\item \textbf{confidence}: $0.0$ to $1.0$, confidence that the group identification is correct
\end{itemize}

Types:
\begin{itemize}[leftmargin=1.1em,itemsep=0pt,topsep=1pt]
\item conjunction: facts that must simultaneously hold
\item chain: transitive multi-hop derivation; strength $=$ weakest link
\item temporal: comparison between timestamps (also emit temporal\_relation, temporal\_holds)
\item aggregation: count/quantifier claim (also emit aggregation\_threshold)
\item negation\_by\_absence: claim refuted because coverage is high but no supporting triple; also emit absence\_topical\_mass ($0$-$1$)
\end{itemize}

Also list "orphan" triples: already-decisive individual
evidence.

IMPORTANT: emit a compound ONLY when the atomic per-triple
scores understate the joint evidence. If individual E, W
are already strong, leave them as orphans.

Output ONE JSON object, no markdown, no prose:

\{\{
\ \ "compounds": [
\ \ \ \ \{\{"type":"...","children":[...],"polarity\_hint":"...",\\
"score":...,"strength":...,"rationale":"...","confidence":...\}\}
\ \ ],
\ \ "orphan\_triple\_ids": [...]
\}\}
\end{promptbox}
\caption{Prompt template for compound-pattern (group)
identification. Emits typed compound BBAs
$(\text{type}, \text{children}, E_\varphi, W_\varphi,
\gamma_\varphi)$ that feed the H-GBF-DST hierarchy.}
\label{fig:prompt_group_identifier}
\end{figure}

Figure~\ref{fig:prompt_group_identifier} shows the details the template used to identify compound-pattern following Key Concept 2 (\ref{sec:concept2}).

\subsection{Details of Validation and Score Generation}
%We used LLMs in the Explanation only setting and in the LLM as judge setting to justify the assessment by generating an explanation that bases the judgment. Figure \ref{fig:prompt_template_validation_explanation} shows the prompt template we created in the LLM as a judge setting for this task.

We use LLMs in the \textit{LLM-as-Judge} settings to justify claim assessments by generating explanations grounded in the extracted knowledge graph. In these settings, the model receives a claim together with a set of triples representing the relevant evidence graph. The prompt instructs the model to reason over these triples and produce an explanation describing how the graph evidence supports or contradicts the claim.

To ensure structured reasoning, the prompt requires the model to first analyze individual triples and explain their relation to the claim before producing a final verdict. The explanation step focuses on identifying a small subset of the most informative triples from the knowledge graph and describing how they contribute to the claim assessment. This encourages the model to ground its reasoning explicitly in graph evidence rather than generating free-form justifications.

The final output is constrained to one of three labels: \textit{CONFIRMED}, \textit{REJECTED}, or \textit{INSUFFICIENT\_EVIDENCE}, corresponding to whether the claim is supported, contradicted, or cannot be determined from the available graph context. Figure~\ref{fig:prompt_template_validation_explanation} shows the prompt template used in the LLM-as-Judge setting.

\begin{figure}[t]
\centering
\begin{promptbox}

\textbf{Prompt Template}
\scriptsize

%\begin{verbatim}
You are an expert at evaluating evidence for claims.
Your task is to determine if a claim is true or false
based on the Reference knowledge graph.

\textbf{Claim:} 
\{Claim text\}
\\
\textbf{Reference knowledge graph:}
\{formatted triples\}
\\
Based on the knowledge graph triples provided,
determine whether the claim is true, false,
or if the Reference knowledge graph is insufficient
to make a CONFIRMED/REJECTED deduction.

First, analyze each triple and explain how it
relates to the claim. Then provide your final verdict as one of:
\\
CONFIRMED \\
 \hspace{1em}   The claim is true based on the evidence.
\\
REJECTED \\
\hspace{1em}    The claim is false based on the evidence.
\\
INSUFFICIENT\_EVIDENCE \\
\hspace{1em}    There is not enough evidence to determine
    whether the claim is true or false.
\\
Format your response as follows: \\.

\textbf{Verdict:}

[CONFIRMED / REJECTED / INSUFFICIENT\_EVIDENCE]
%\end{verbatim}
\end{promptbox}

\caption{Prompt template used for validation and the generation of scores}
\label{fig:prompt_template_validation_explanation}

\end{figure}

%===========================================================================
% Extraction steps table
%===========================================================================

\section{Triple Extraction Statistics}
\label{app:pipeline_stats}
Table~\ref{tab:extract_match_stats} reports the extraction and
matching stages per benchmark. \emph{Extracted} is the raw triple
count summed over all evidence sources; \emph{Matched} is the
count surviving cosine-similarity matching against the claim at
$\tau{=}0.60$, which is what enters the fusion. \emph{Pruning} is
$1-\text{Matched}/\text{Extracted}$; \emph{Coverage} is the
fraction of claims retaining at least one matched triple; and
\emph{Matched/claim} is Matched divided by the coverage numerator,
i.e.\ the mean evidence budget per operable claim.

The pruning ratios differ sharply across modes. Gold and Docs
discard $87$--$88\%$ of extracted triples at the similarity gate,
so the fusion sees only a strongly on-topic subset, whereas Answer
discards $13\%$ because its LLM-generated evidence is already
claim-focused. The resulting evidence budgets span more than an
order of magnitude, from $5.3$ matched triples per claim on Answer
to $92.2$ on Docs, which is what makes the root-level filter
benchmark-dependent (Section~\ref{sec:implementation}).

Beyond count, the matched triples also differ in per-triple mass:
the mean strength of indirect polar triples ($|E|{=}1$) is
$\bar{W} \in [0.36, 0.51]$ across benchmarks, so an average polar
leaf contributes $\bar{m}_C \approx 0.1$ mass, while direct polar
triples ($|E|{=}2$) reach $\bar{m}_C \approx 0.95$.

\begin{table*}[t]
\centering
\resizebox{\textwidth}{!}{%
\begin{tabular}{lrrrrrrr}
\toprule
\textbf{Benchmark} & \textbf{Sources} & \textbf{Triples/src}
  & \textbf{Extracted} & \textbf{Matched} & \textbf{Pruning}
  & \textbf{Coverage} & \textbf{Matched/claim} \\
\midrule
Gold      & 2{,}113 &  98.1 & 207{,}342 & 27{,}073 & 86.9\% & 565/588         & 47.9 \\
Answer    & 1{,}083 &   4.4 &   4{,}780 &  4{,}153 & 13.1\% & 785/787         &  5.3 \\
Docs      & 5{,}222 & 131.5 & 686{,}718 & 81{,}040 & 88.2\% & 879/1{,}041     & 92.2 \\
PubHealth & 1{,}216 &  62.3 &  75{,}709 & 19{,}364 & 74.4\% & 1{,}116/1{,}166 & 17.4 \\
\bottomrule
\end{tabular}}
\caption{\small Extraction and matching statistics per benchmark
(GPT-4.1 extractor, $\tau{=}0.60$).}
\label{tab:extract_match_stats}
\end{table*}

\section{Computational cost}
\label{app:compute}
For AVeriTeC, the $1{,}200$ selected claims comprise
approximately $14.6$M input tokens, computed as
$(19 + 28 + 84 + 4{\times}3000) \times 1{,}200$ for the claim,
answer, gold and background documents respectively. Graph
construction with Wikidata enrichment produced approximately
$80$M output tokens, for about $95$M processed in total. For
PubHealth, the $1{,}230$ selected claims comprise approximately
$3.2$M input tokens ($2{,}600$ per claim), with graph
construction adding approximately $27$M, for about $32$M
processed.

Per claim, graph extraction issues on average $21$ LLM calls
(three calls per evidence document, and 4 documents included, one call per claim text, one per answer and one per gold document), triple scoring one call per retained triple, and verdict generation one further call when the
LLM-as-judge variant is used; \method\ itself adds none. Offline
knowledge-graph construction cost approximately \$602 for AVeriTeC
and \$221 for PubHealth (GPT-4.1 API, 10\% discount), and scoring
the Steiner-pruned matched subgraphs a further \$129. Once the
$(E_i, W_i)$ scores are cached, \method\ adds no LLM calls: we
reuse the cached scores, without-KG verdicts, and LLM-as-judge
verdicts across every subsequent fusion ablation, so each
additional comparison is essentially LLM-free. Experiments ran on
\texttt{Intel(R) Xeon(R) Platinum 8480+} nodes.

\section{Compositional Operator Definitions}
\label{app:operators}
Each compound node $\varphi$ has children
$\{c_1,\dots,c_l\} \subseteq \text{leaves} \cup \text{compounds}$
and a type-specific operator computing a consistency bound
$\tilde{m}_\varphi$ from the children's BBAs
(Table~\ref{tab:operators}).

\paragraph{Conjunction.} All children must jointly support the
compound proposition, and a single refutation breaks it, giving
noisy-AND on support and noisy-OR on refutation.

\paragraph{Chain.} Transitive derivation: the compound is as
strong as its weakest positive link, while the strongest
refutation propagates.

\paragraph{Temporal.} An ordering relation (before/after/overlaps)
between children is assessed by the group identifier. With
$\mu = \min_i(m_i(\{C\}) + m_i(\{R\}))$ the minimum combined polar
mass across children, a holding relation with supportive polarity
gives $\tilde{m}_\varphi(\{C\}) = \mu$ and
$\tilde{m}_\varphi(\{R\}) = 0$; otherwise the assignment is
flipped.

\paragraph{Aggregation.} The compound holds when a
soft-thresholded count of supporting children exceeds $\tau_a$.
With $a = \sigma(2(\sum_i m_i(\{C\}) - \tau_a))$ and
$\bar{r} = \frac{1}{l}\sum_i m_i(\{R\})$, opposing evidence passes
through attenuated by $(1-a)$ and vanishes once the threshold is
met. $\tau_a$ is supplied by the group identifier, with default
$1$.

\paragraph{Negation by absence.} A local closed-world inference:
the subgraph covers the topic, but no retrieved triple supports the
specific claim. Refutation mass is proportional to the absence of
support, scaled by the coverage estimate $\kappa$.

In each case $\tilde{m}_\varphi(\{C,R\}) = 1 -
\tilde{m}_\varphi(\{C\}) - \tilde{m}_\varphi(\{R\})$, with the two
polar terms rescaled proportionally if they sum above $1$. This
cannot arise for the leaf-only hierarchies the group identifier
produces, since the L2 construction makes every leaf BBA
single-sided, but the guard is required for compounds whose
children are themselves compounds.
% ===========================================================================
% top k ablation 
% ===========================================================================
\subsection{Effect of root-level top-$k$ filtering}
\label{app:topk_ablation}
Table~\ref{tab:app_topk_ablation} compares Hybrid Acc / mF1
at $k{=}0$ (no filter) and at the per-benchmark deployed
$k$, both evaluated on the deployed configuration with
$\kappa_{\text{refute}}$. Filtering improves both Gold
($+0.70$ mF1) and Docs ($+1.49$ mF1); Answer and PubHealth
use $k{=}0$ so the two rows coincide by construction. The
predicted $k$ never degrades a benchmark.

\begin{table}[t]
\centering \small
\setlength{\tabcolsep}{5pt}
\begin{tabular}{lrrcc}
\toprule
Mode      & $n$   & $k$ & Hyb filter off & Hyb K=dep \\
\midrule
Gold      &  588 & 1 & 67.18 / 50.36 & \textbf{68.88 / 51.06} \\
Answer    &  787 & off & 75.73 / 55.90 & 75.73 / 55.90 \\
Docs      & 1041 & 4 & 68.40 / 50.66 & \textbf{69.74 / 52.14} \\
PubHealth & 1166 & off & 67.75 / 54.03 & 67.75 / 54.03 \\
\bottomrule
\end{tabular}
\caption{Hybrid Acc / mF1 (\%) with root filtering off vs the deployed
$k$, under $\kappa_{\text{refute}}$. Filtering improves the dense evidence modes, Gold and Docs, and is disabled by construction on the smaller evidence-pool modes, Answer and PubHealth.}
\label{tab:app_topk_ablation}
\end{table}
% ===========================================================================
% Conflict-preserving fusion: unnormalized conjunctive combination + m(∅)
% ===========================================================================

\section{Conflict-preserving fusion}
\label{sec:conflict_appendix}

\subsection{Yager conflict mass}
\label{sub:app_yager_k}
Yager's rule folds the conflict term
$K = 1 - s_C - s_R + s_\Theta$ into $m(\Theta)$, so the amount of
conflict absorbed by the fusion is not observable in its output.
We recompute $K$ per claim from the cached per-triple L2 BBAs to
quantify it. Table~\ref{tab:app_yager_k} reports the distribution
over all claims and over the subset carrying genuine
disagreement, defined as at least two positively- and two
negatively-scored triples. Counts are restricted to claims with
at least one matched triple, since $K$ is undefined otherwise.

Conflict is substantial on three of the four benchmarks: mean $K$
reaches $0.21$ on PubHealth, $0.16$ on Gold, and $0.11$ on Docs,
against $0.03$ on Answer. On the disagreement subset, it exceeds
$0.6$ everywhere, and roughly $80\%$ of those claims resolve to
NEI under the deployed argmax rule. Conflict and ignorance are
therefore not merely conflated in principle---on the claims where the distinction matters, the conflict term dominates and the resulting verdict is indistinguishable from one produced by an absence of evidence. This is the gap the $m(\emptyset)$
formulation below is scoped to, and the
benchmark with the largest conflict mass is the one on which that diagnostic is significant.

\begin{table}[t]
\centering
\small
\setlength{\tabcolsep}{4pt}
\begin{tabular}{lrrrrrr}
\toprule
 & \multicolumn{3}{c}{\textbf{All claims}}
 & \multicolumn{3}{c}{\textbf{Disagreement}} \\
\cmidrule(lr){2-4} \cmidrule(lr){5-7}
\textbf{Mode} & $n$ & $\bar{K}$ & $K{=}0$ & $n$ & $\bar{K}$ & NEI \\
\midrule
Gold      &  565 & 0.16 & 70.3\% &  99 & 0.68 & 78.8\% \\
Answer    &  785 & 0.03 & 91.8\% &  18 & 0.51 & 88.9\% \\
Docs      &  879 & 0.11 & 78.4\% & 119 & 0.64 & 74.8\% \\
PubHealth & 1116 & 0.21 & 63.7\% & 240 & 0.72 & 79.6\% \\
\bottomrule
\end{tabular}
\caption{Recomputed Yager conflict mass per benchmark. $K{=}0$
gives the fraction of claims with no conflict; NEI the fraction
resolving to abstention. The disagreement subset comprises claims
with at least two positively- and two negatively-scored triples.}
\label{tab:app_yager_k}
\end{table}

\paragraph{Separating disagreement from ignorance.}
In our framing of $\Theta=\{C,R\}$, when one source supports $\{C\}$
and another supports $\{R\}$, their intersection is $\emptyset$,
and Yager's rule folds that product into $m(\Theta)$. The two
distinct states (\emph{sources disagree} and \emph{sources are
silent}) share a single number. The unnormalized conjunctive
rule~\cite{smets1990tbm} keeps them apart. With
$s_C = \prod_i (m_i(\{C\}){+}m_i(\Theta))$,
$s_R = \prod_i (m_i(\{R\}){+}m_i(\Theta))$ and
$s_\Theta = \prod_i m_i(\Theta)$:
\begin{align}
m(\{C\}) &= s_C - s_\Theta, \\
m(\{R\}) &= s_R - s_\Theta, \\
m(\Theta) &= s_\Theta, \label{eq:mTheta_unnorm}\\
m(\emptyset) &= 1 - s_C - s_R + s_\Theta. \label{eq:mEmpty_unnorm}
\end{align}
Yager's rule returns $m_{\text{Yager}}(\Theta) = m(\Theta) +
m(\emptyset)$: Eqs.~\ref{eq:mTheta_unnorm} and
\ref{eq:mEmpty_unnorm} are summed into one quantity that cannot be
inverted. Here $m(\emptyset)$ tracks \emph{contested} claims and
$m(\Theta)$ \emph{underdetermined} ones.

Raw $m(\emptyset)$ suffers from \emph{auto-conflict}%
~\cite{destercke2013conflict}: it grows with the number of
combined sources and saturates toward $1$. This predicts a
specific failure on our densest benchmark, and the prediction
holds, on Docs, raw $m(\emptyset)$ gives a Cohen's $d$ of only
$0.08$, while the pairwise-normalised 
form $c_{\text{pair}} = n_+ n_- / \binom{n_+ + n_-}{2}$ recovers
$d{=}0.19$. We therefore restrict the combination to the same
top-$k$ subset used in the main fusion and report
$m(\emptyset)/(m(\emptyset){+}m(\Theta))$ on retrieval-dense modes.

%\paragraph{Empirical separation.}
%On the deferred subset (claims where standalone H-GBF returns
%NEI), we split claims into A, true-NEI cases the Vanilla-LLM
%converted into a polar commitment, and C, true-polar cases it
%resolved correctly. Under Yager fusion, six mass-space
%features, $m(C)$, $m(R)$, $m(\Theta)$, $|m(C){-}m(R)|$,
%$\min(m(C),m(R))$, and their linear composites give A-vs-C
%Cohen's $d$ whose $95\%$ bootstrap CIs cross zero on every
%benchmark. Under conflict-preserving fusion, $m(\emptyset)$
%separates the two states on one benchmark only: PubHealth
%($d = 0.42$ [$0.18, 0.69$], AUC $= 0.62$ [$0.56, 0.69$];
%$n_A{=}80$, $n_C{=}273$). The AVeriTeC modes point the same way
%(Gold $d{=}0.27$, Answer $0.19$, Docs $0.08$) but their CIs
%include zero, and with $n_A \in [20,50]$ we could not detect an
%effect of this size even if present. The significant separation
%appears where conflict is most prevalent, where PubHealth is $49.7\%$
%misleading-Reje (Table~\ref{tab:evidence_quality}). However, it vanishes
%where it is not frequent. We therefore claim only that on PubHealth,
%conflict-preserving fusion measurably disaggregates the two
%abstention states.

\paragraph{Class-prior bound on conflict gating.}
Converting $m(\emptyset)$ into a rule that blocks deferral yields
macro-F1 changes within paired-bootstrap $95\%$ CIs of zero on all
four benchmarks, with significant accuracy losses on three. The
reason is structural: ignorance-driven abstentions outnumber
conflict-driven ones by $3$--$6{:}1$ on the deferred subset, so any
conflict-triggered override is bounded below $50\%$ precision by
the class prior, which is possibly the reason that unconditional deferral can be the
correct default.

% ===========================================================================
% Cost-sensitive decoder ablation — full details
% ===========================================================================

\section{Cost-sensitive Verdict Rule}
\label{app:cost-sensitive}

The verdict rule in H-GBF is an unweighted $\arg\max$ over
$(m(C), m(R), m(\Theta))$, which optimises accuracy rather than
macro-F1 and, on an imbalanced three-class task, under-predicts
the minority class. We test whether this accounts for part of the
macro-F1 deficit on the retrieval-limited benchmarks by replacing
it with an ignorance-weighted rule
$\arg\max\bigl(m(C),\, m(R),\, \alpha\, m(\Theta)\bigr)$, in the
manner of evidence-theoretic decision
rules~\cite{denoeux2019decision,smets2005decision}. Values of
$\alpha>1$ increase abstention and therefore deferral to the
parametric baseline. We select $\alpha$ per benchmark on a
$50/50$ dev split and evaluate on the held-out half, computing
all three systems on identical test claim IDs so that the paired
differences are comparable.

Table~\ref{tab:app_cost_sensitive} reports the outcome. On Docs
and PubHealth the weighted rule improves macro-F1 over $\arg\max$
by $6.34$ and $4.09$ points, both CI-significant; on Gold and
Answer the dev-selected $\alpha$ yields no significant change.
The improvement does not extend to the parametric baseline: none
of the four differences against Vanilla-LLM is significant, and
three are negative. 

The mechanism is visible when the weighted column is compared with the Vanilla column: on Docs and PubHealth the weighted rule lands within about one point of Vanilla-LLM (50.07 vs.\ 49.85 and 55.11 vs.\ 56.34). At the selected $\alpha$, 79--86\% of verdicts on these two benchmarks come from deferral rather than from the fusion, so what the weighted rule recovers is the cost of committing under unreliable evidence, not an improvement in the fused signal. This places the two deficits in the main results as artefacts of the decision rule rather than limits of the fusion itself. We retain
the unweighted rule in the deployed system, since $\alpha$ is
tuned per benchmark and its gains are produced by deferral.

\begin{table}[t]
\centering
\small
\begin{tabular}{lrrrr}
\toprule
\textbf{Mode} & $\alpha^{*}$ & argmax & Vanilla & weighted \\
\midrule
Gold      & 10.0 & 48.50 & 50.99 & 48.71 \\
Answer    &  2.5 & 53.07 & 52.68 & 52.29 \\
Docs      &  5.0 & 43.73 & 49.85 & \textbf{50.07}$^{\ast}$ \\
PubHealth & 10.0 & 51.02 & 56.34 & 55.11$^{\ast}$ \\
\bottomrule
\end{tabular}
\caption{\small Macro-F1 under the unweighted and ignorance-weighted
verdict rules, on identical test-half claims (seed$\,{=}\,$42).
$^{\ast}$ marks a weighted-vs-argmax difference whose
paired-bootstrap $95\%$ CI excludes zero; all four
weighted-vs-Vanilla differences are non-significant.}
\label{tab:app_cost_sensitive}
\end{table}
\section{Additional analyses}
\label{app:ablation}

%\subsection{Ablation of Inference Methods}
%Table~\ref{tab:pure_ablation} reports committed accuracy and
%commit rate for the three inference methods. Their macro-F1 on
%the same claims is $39.24$/$47.78$/$47.00$ on Gold,
%$49.26$/$53.89$/$54.03$ on Answer, $16.55$/$38.70$/$37.97$ on
%Docs, and $46.57$/$46.64$/$45.63$ on PubHealth, for the LLM
%judge, flat fusion, and the hierarchy, respectively.

\subsection{The Confidence Parameter $\gamma_\varphi$}
\label{app:llm_params}
The confidence $\gamma_\varphi$ is supplied by the group
identifier rather than computed from the evidence. It expresses
how certain the identifier is that a compound was correctly
formed, and enters twice. Once in the mixture weight
$\lambda_\varphi$ and again in Shafer discounting. Since it is
not measured against any external criterion, we report how far
the deployed results depend on its value.

\subsubsection{Sensitivity to $\kappa$ and $\gamma_\varphi$}
\label{app:kappa_gamma_sensitivity}
Both parameters scale the polar mass reaching the root, so their
influence on the output bounds how much the choice of either
matters. We re-evaluate the hierarchy offline while varying each:
$\kappa$ pinned across $[0,1]$, $\kappa$ scaled to
$0.5\times$--$1.5\times$ its computed value, and $\gamma_\varphi$
pinned across $[0,1]$. Table~\ref{tab:app_kappa_gamma} reports the
largest resulting change in Hybrid macro-F1.

On Answer and Gold, both parameters have limited influence:
macro-F1 varies by at most $1.48$ points under $\kappa$ and $1.18$
under $\gamma_\varphi$ across their full ranges, and by less under
$\pm 50\%$ scaling on Answer. On Docs and PubHealth the variation
is larger, reaching $5.70$ and $3.63$ points respectively, but is
monotonic and directionally consistent for both parameters:
reducing either weakens the polar mass reaching the root, which
increases abstention and consequently deferral to the parametric
baseline. On these two benchmarks, the baseline outperforms the
fusion, so increased deferral raises Hybrid macro-F1. The observed
sensitivity therefore reflects the abstention rate of the decision
layer rather than the quality of the fused evidential signal.

\begin{table}[t]
\centering
\resizebox{\linewidth}{!}{%
%\small
\begin{tabular}{lrccc}
\toprule
\textbf{Mode} & $n$ & $\kappa \in [0,1]$ & $\kappa \times [0.5,1.5]$ & $\gamma_\varphi \in [0,1]$ \\
\midrule
Gold      &  588 & 1.48 & 1.86 & 1.18 \\
Answer    &  787 & 0.59 & 0.33 & 0.78 \\
Docs      & 1041 & 5.15 & 5.21 & 5.70 \\
PubHealth & 1166 & 3.63 & 2.61 & 2.81 \\
\bottomrule
\end{tabular}}
\caption{\small Largest change in Hybrid macro-F1 over the swept range of
each parameter.}
\label{tab:app_kappa_gamma}
\end{table}

% this table belongs to but moved up to stay in page above \section{Paired bootstrap confidence intervals}
\begin{table*}[t]
\centering
\small
\resizebox{\textwidth}{!}{%
\begin{tabular}{llccccc}
\toprule
 & & \multicolumn{3}{c}{\textbf{GPT-4.1}} & \textbf{Gemma-4-31B-it} & \textbf{Llama-3.3-70B} \\
\cmidrule(lr){3-5}
\textbf{Mode} & \textbf{Metric} & vs Vanilla & vs RAG & vs GraphRAG & vs Vanilla & vs Vanilla \\
\midrule
Gold      & Acc & $+0.85$ [$-1.87$, $+3.57$] & $+12.41$ [$+6.63$, $+17.86$]* & $+19.73$ [$+14.80$, $+24.49$]* & $+2.21$ [$+0.00$, $+4.42$] & $-3.33$ [$-5.60$, $-1.23$]* \\
          & mF1 & $-2.78$ [$-6.16$, $+0.55$] & $-0.66$ [$-6.42$, $+5.20$] & $+7.57$ [$+2.41$, $+12.84$]* & $+0.82$ [$-2.12$, $+3.79$] & $-3.07$ [$-5.58$, $-0.72$]* \\
Answer    & Acc & $+3.56$ [$+1.53$, $+5.60$]* & $+13.99$ [$+10.18$, $+17.68$]* & $+23.03$ [$+18.83$, $+27.10$]* & $+5.21$ [$+3.05$, $+7.24$]* & $+0.91$ [$-1.55$, $+3.24$] \\
          & mF1 & $+1.68$ [$-0.56$, $+3.73$] & $+0.13$ [$-4.28$, $+4.71$] & $+7.86$ [$+3.28$, $+12.61$]* & $+5.17$ [$+3.02$, $+7.35$]* & $-0.62$ [$-3.53$, $+2.21$] \\
Docs      & Acc & $-0.48$ [$-1.73$, $+0.77$] & $+15.08$ [$+11.43$, $+19.02$]* & $+45.63$ [$+41.59$, $+49.86$]* & $+0.29$ [$-0.48$, $+1.06$] & $-0.20$ [$-0.69$, $+0.29$] \\
          & mF1 & $-0.55$ [$-1.61$, $+0.52$] & $+1.96$ [$-2.03$, $+6.43$] & $+32.45$ [$+28.63$, $+36.37$]* & $-0.35$ [$-1.37$, $+0.53$] & $-0.02$ [$-0.41$, $+0.44$] \\
PubHealth & Acc & $+0.69$ [$-1.03$, $+2.49$] & $+1.11$ [$-1.54$, $+3.86$] & $+15.87$ [$+12.69$, $+19.13$]* & $+2.32$ [$+0.09$, $+4.72$]* & $-0.70$ [$-2.70$, $+1.39$] \\
          & mF1 & $-2.42$ [$-4.59$, $-0.29$]* & $-5.49$ [$-8.77$, $-2.17$]* & $+3.55$ [$+0.27$, $+7.08$]* & $-2.33$ [$-4.69$, $+0.16$] & $-2.97$ [$-4.70$, $-1.08$]* \\
\bottomrule
\end{tabular}}
\caption{\small H-GBF (full) minus baseline, in points, with paired
bootstrap $95\%$ CIs (2{,}000 resamples, accuracy and macro-F1 computed on
the same resampled claims). * marks intervals excluding zero.
Differences are computed on claims with a verdict from both systems
(e.g.\ $1{,}040$ of $1{,}041$ on Docs), so they can differ slightly
from Table~\ref{tab:main_results}.}
\label{tab:app_ci}
\end{table*}

\section{Cross-LLM analysis}
\label{app:cross_llm}
Table~\ref{tab:cross_llm}(with GPT-4.1 in Table~\ref{tab:main_results})
report the method with three different language models performing triple scoring, group
identification, and the Vanilla-LLM baseline, while holding
extraction fixed to GPT-4.1 across all runs. This comparison isolates how far
H-GBF depends on the capability of the model driving the fusion,
independently of graph quality.
The Llama-3.3-70B rows expose the condition under which H-GBF
operates.  Using the same graphs and group-identifier prompt as GPT-4.1 and Gemma-4-31B-it, under Llama-3.3-70B, H-GBF
reduces to flat fusion over orphan leaves, and its
accuracy falls accordingly. Further inspection shows it emits at least one compound for only $7.3\%$, $19.2\%$, and $2.0\%$ of claims on Gold, Answer,
and Docs, against ${\sim}96\%$ for GPT-4.1. Therefore, once the hierarchy is empty, most claims resolve to
NEI and defer to the Vanilla-LLM verdict, so on Docs it is indistinguishable from Vanilla ($66.83$ against $67.03$ accuracy). Gains over Vanilla appear only where the group
identifier produces a non-trivial hierarchy (GPT-4.1, Gemma-4-31B-it).
H-GBF is thus bounded above by the group identifier’s compositional
capability. Deferral anchors abstained cases to the Vanilla-LLM prior,
but wrong symbolic commitments can still reduce performance.

In addition, Per-class inspection shows REJ precision on PubHealth is statistically indistinguishable across the three models ($57.4\%$, $67.3\%$, $56.2\%$; overlapping $95\%$ CIs), so negation-by-absence does not inflate false refutations under the sparser compound emission of the weaker models.

\section{Paired bootstrap confidence intervals}
\label{app:ci}

Table~\ref{tab:app_ci} reports the differences between H-GBF (full)
and each baseline with paired bootstrap confidence intervals, from
which the significance markers in Tables~\ref{tab:main_results}
and~\ref{tab:cross_llm} are derived.

\section{L1 versus L2 BBA construction}
\label{app:l1_l2}
We replace the squared amplitude by a linear one,
$m_i(\{C\}) = \tfrac{\max(E_i,0)}{2} W_i$ (and symmetrically for
$\{R\}$), for both leaf and compound BBAs, keeping all other
components of the deployed configuration fixed (GPT-4.1, cached scored
triples, $\kappa_{\text{refute}}$, per-benchmark root top-$k$, Hybrid
deferral). Table~\ref{tab:app_l1_l2} reports the result.

\begin{table}[t]
\centering
\resizebox{\columnwidth}{!}{%
\begin{tabular}{lcccc}
\toprule
\textbf{Mode} & \textbf{L2 (ours)} & \textbf{L1} & $\Delta$Acc & $\Delta$mF1 \\
\midrule
Gold      & 68.88 / 51.06 & 69.90 / 51.50 & $-1.02$ & $-0.45$ \\
Answer    & 75.73 / 55.90 & 75.98 / 55.83 & $-0.25$ & $+0.07$ \\
Docs      & 69.74 / 52.14 & 67.63 / 48.46 & $+2.11$* & $+3.69$* \\
PubHealth & 67.75 / 54.03 & 65.87 / 52.98 & $+1.89$* & $+1.05$ \\
\bottomrule
\end{tabular}}
\caption{\small Hybrid accuracy / macro-F1 under the L2 and L1 BBA
constructions (GPT-4.1). $\Delta$ = L2 $-$ L1; * marks paired bootstrap
$95\%$ CIs excluding zero (2{,}000 resamples). Under L1 the standalone
commit rate rises on Gold and Answer and roughly doubles on Docs, and
is unchanged on PubHealth.}
\label{tab:app_l1_l2}
\end{table}

\section{Summation versus Yager fusion}
\label{app:summation}
We replace Yager's rule at the root by a signed sum
$S=\sum_i \bigl(m_i(\{C\})-m_i(\{R\})\bigr)$, keeping the hierarchy,
$\kappa$, root top-$k$ and deferral fixed (GPT-4.1). The verdict is
\textsc{Confirmed} if $S>\theta$, \textsc{Rejected} if $S<-\theta$ and
\textsc{Insufficient Evidence} (deferred) otherwise. Without a
threshold ($\theta{=}0$), summation commits on almost every claim and
is significantly worse than Yager on seven of eight cells. With
$\theta$ tuned for macro-F1 on a held-out half of each benchmark, it
matches Yager, but on Docs and PubHealth only by deferring $95$--$96\%$
of claims, so that it largely reproduces the Vanilla-LLM baseline.

\begin{table}[t]
\centering
\resizebox{\columnwidth}{!}{%
\begin{tabular}{lccc}
\toprule
\textbf{Mode} & \textbf{Yager (ours)} & \textbf{Sum} ($\theta{=}0$) & \textbf{Sum} ($\theta_{\text{dev}}$) \\
\midrule
Gold      & 68.88 / 51.06 & 66.33 / 45.48* & 68.71 / 53.06 (77) \\
Answer    & 75.73 / 55.90 & 72.68* / 48.91* & 75.60 / 55.88 (58) \\
Docs      & 69.74 / 52.14 & 64.55* / 42.95* & 70.32 / 52.86 (96) \\
PubHealth & 67.75 / 54.03 & 60.55* / 44.49* & 67.32 / 56.35* (95) \\
\bottomrule
\end{tabular}}
\caption{\small Hybrid accuracy / macro-F1 with Yager versus signed-sum
root fusion (GPT-4.1). Parentheses: \% of claims deferred to
Vanilla-LLM under the tuned threshold. * marks paired bootstrap $95\%$
CIs of the difference to Yager excluding zero (2{,}000 resamples).}
\label{tab:app_summation}
\end{table}